\documentclass[letterpaper]{article} 
\usepackage{aaai2027}  
\usepackage[hyphens]{url}  
\usepackage{graphicx} 
\usepackage{natbib}  
\usepackage{caption} 
\usepackage{algorithm}
\usepackage{algorithmic}
\usepackage{pdfpages}

\usepackage{newfloat}
\usepackage{listings}
\DeclareCaptionStyle{ruled}{labelfont=normalfont,labelsep=colon,strut=off} 
\floatstyle{ruled}
\newfloat{listing}{tb}{lst}{}
\floatname{listing}{Listing}

\usepackage{booktabs}

\usepackage[utf8]{inputenc} 
\usepackage[T1]{fontenc}    
\usepackage{url}            
\usepackage{booktabs}       
\usepackage{amsfonts}       
\usepackage{nicefrac}       
\usepackage{microtype}      
\usepackage{xcolor}         
\usepackage{amsmath}
\usepackage{amssymb}
\usepackage{comment}

\usepackage{multirow}
\usepackage{adjustbox}
\usepackage{graphicx}
\usepackage{rotating}

\usepackage{booktabs}
\usepackage{adjustbox}
\usepackage{arydshln}

\usepackage{makecell}
\usepackage{csquotes}

\usepackage{graphicx}

\title{MO-GEPA: Pareto-Aware Multi-Objective Search in Reflective Text Evolution}
\author{
    Shabnam Hassani, Amin Nikanjam, Soroosh Shahtalebi
}
\affiliations{
    Huawei Canada, Toronto, Canada\\

 \{amin.nikanjam1, soroosh.shahtalebi\}@huawei.com, hassani.shabnam@h-partners.com
}

\newcommand{\mogepa}[1]{MO-GEPA}

\begin{document}

\maketitle

\begin{abstract}
Large language models are highly sensitive to prompt design, motivating reflective prompt optimization methods that automate this process. Recent reflective optimizers such as GEPA achieve strong performance by using natural-language reflection to diagnose failures and propose prompt mutations, but practical prompt optimization often involves competing objectives, such as maximizing task performance while minimizing inference cost. 
We propose \textbf{Multi-Objective GEPA} (\textbf{\mogepa{}}), which extends GEPA's existing Pareto-based multi-objective capability 
to incorporate Pareto-aware candidate selection and a diversity-aware archive to discover and retain distinct accuracy–cost trade-offs. Unlike existing cost-aware methods such as MO-CAPO, which varies prompts by template-based crossover and rephrasing, \mogepa{} proposes each mutation by reflecting on execution feedback. 
Our empirical evaluations on three tasks and two open-weight models show that, across six model--dataset settings, the best \mogepa{} variant achieves lower (better) noisy R2 (nR2) and higher optimistic and pessimistic hypervolume than MO-CAPO and NSGA-II-PO in five settings Across six model–dataset settings, all three \mogepa{} configurations achieve lower nR2 and higher optimistic and pessimistic hypervolume than MO-CAPO and NSGA-II-PO in five settings. The diversity-aware archive keeps 36\% fewer prompts than the full candidate-pool front of the same runs, while preserving nearly the same front quality (99.2\% of that front's training-set hypervolume on average), and its selected prompt remains non-dominated within its front on test data in 12 of 18 runs, versus 7 for the Pareto-based variant. When the prompt with the highest training accuracy is selected from each discovered front, the diversity-aware variant reaches accuracy within 0.03 of single-objective GEPA at $2.3\text{--}9.2\times$ lower inference cost. These results demonstrate the potential of reflective prompt evolution to effectively optimize competing objectives, and show that explicit diversity preservation yields a more compact and practically useful set of accuracy--cost trade-offs.

\end{abstract}

\section{Introduction}
Large Language Models (LLMs) have demonstrated remarkable capabilities in various tasks, yet their performance remains highly sensitive to the specific phrasing of the prompts \cite{bussing2026mocapo}. This sensitivity has motivated a shift from manual prompt engineering to automated optimization frameworks. Early approaches, such as OPRO \cite{yang2023large} and PromptBreeder \cite{fernando2023promptbreeder}, laid the groundwork for iterative prompt refinement using LLMs as optimizers. More recently, GEPA \cite{agrawal2025gepa} introduced a reflective evolutionary approach in which an LLM analyzes execution feedback, identifies sources of failure, and proposes natural-language prompt mutations outperforming Reinforcement Learning (RL) methods such as GRPO \cite{shao2024deepseekmath} and specialized optimizers such as MIPROv2 \cite{agrawal2024mipro}.

Despite these advances, existing reflective optimizers still face challenges in balancing multiple competing objectives, such as maximizing task performance while minimizing inference cost or latency \cite{bussing2026mocapo}. 
GEPA supports multi-objective optimization through Pareto-based candidate selection; however, its built-in mechanism tracks candidates that are best on individual frontier dimensions rather than maintaining the complete set of non-dominated solutions in the multi-objective space \cite{agrawal2025gepa}. As a result, candidates that are globally non-dominated but do not achieve the best score on any individual frontier dimension may be excluded from subsequent search even though they could be valuable for reflective mutations. Moreover, GEPA does not explicitly incorporate mechanisms for preserving diversity across the Pareto front or for systematically analyzing and selecting among Pareto-optimal trade-offs. In contrast, recent work such as MO-CAPO \cite{bussing2026mocapo} addresses multi-objective trade-offs through cost-aware budget allocation.

To address these challenges, in this paper, we introduce \mogepa{}
, a multi-objective extension of GEPA that integrates Pareto-aware criteria into candidate acceptance and parent selection while retaining GEPA's reflective mutation mechanism. Instead of GEPA's frontier-based candidate selection, \mogepa{} incorporates 
a Pareto-aware strategy to select parents from the non-dominated set of the candidate pool, allowing intermediate trade-offs to participate in subsequent mutations. Also, it leverages a distance-based diversity archive~\cite{deb2002fast}. These strategies explicitly retain spatially separated, non-dominated candidates and use them to guide parent selection, encouraging the optimizer to explore different regions of the Pareto front rather than repeatedly favoring candidates that are optimal along only a subset of frontier dimensions. This enables broader coverage of diverse trade-offs among competing objectives while avoiding the need to collapse multiple objectives into a predefined scalar preference. 


We evaluate \mogepa{} on three tasks and two open-weight models, comparing it with initial prompts, Single-Objective GEPA \cite{agrawal2025gepa}, EvoPromptGA \cite{guo2024connecting}, CAPO \cite{zehle2025capo}, MO-CAPO \cite{bussing2026mocapo}, and NSGA-II-PO \cite{deb2002fast}. Our evaluation considers both the quality of the discovered Pareto fronts and the practical usefulness of the resulting prompt alternatives, including their behavior on held-out data. The results show that \mogepa{} finds better Pareto fronts than MO-CAPO and NSGA-II-PO in five of six settings, and fronts of comparable quality to Naive-MO-GEPA. 
We further find that the diversity archive 
keeps 36\% fewer prompts than the full candidate-pool front of the same run while retaining on average 99.2\% of that front's training-set hypervolume and nearly the same test-set front quality, and that the archive's selected prompt more often remains non-dominated within its own front on test data than that of the Pareto-based variant. Finally, when each front is reduced to its prompt with the highest training accuracy, \mogepa{} comes close to the accuracy of single-objective GEPA at substantially lower inference cost. Our contributions in this paper are threefold:
\begin{enumerate}
\item We introduce \mogepa{}, a Pareto-aware extension of GEPA that integrates Pareto-based reasoning directly into reflective candidate selection and search.
\item We develop a diversity-aware archive within \mogepa{} to preserve coverage of the objective space during parent selection, and use a Pareto-only configuration as a controlled ablation to isolate the contribution of diversity preservation.
\item We provide a systematic evaluation across three tasks and two open-weight models, comparing MO-GEPA with GEPA and existing multi-objective optimizers. We assess both Pareto-front quality and the practical accuracy--cost characteristics of selected prompts.
\end{enumerate}


\section{Related Work} \label{sec:related}

\textbf{Reflective Prompt Optimization:} The field of automated prompt engineering has evolved from early iterative refinement methods to sophisticated “LLMs-as-optimizers” frameworks such as OPRO \cite{yang2023large} and PromptBreeder \cite{fernando2023promptbreeder}. A significant advancement is GEPA \cite{agrawal2025gepa}, which uses natural language reflection to diagnose failures and propose textual mutations, enabling it to learn high-level rules from relatively few rollouts. GEPA has been shown to outperform leading prompt optimizers such as MIPROv2 \cite{agrawal2024mipro} and RL-based methods such as GRPO \cite{shao2024deepseekmath}. However, while GEPA supports Pareto-based candidate selection for multi-objective optimization, its existing mechanism primarily tracks candidates that are best on at least one frontier dimension (e.g., a validation instance or objective), which can exclude candidates that are non-dominated in the full multi-objective sense. Moreover, GEPA does not provide explicit mechanisms for Pareto-front diversity preservation or systematic post-Pareto trade-off analysis, motivating more comprehensive multi-objective extensions.

\textbf{Multi-Objective Prompt Optimization:} Optimizing prompts for a single performance metric often overlooks critical real-world constraints such as inference cost, latency, and token usage. MO-CAPO \cite{bussing2026mocapo} addresses these competing objectives by jointly optimizing performance and cost through a budget allocation strategy. GEPA \cite{agrawal2025gepa} also supports Pareto-based candidate selection, but its multi-objective features are limited. \mogepa{} extends this capability by incorporating Pareto-aware selection criteria directly into the search process, including mechanisms for diversity preservation.

\textbf{Evolutionary Multi-Objective Optimization (EMO):} The strategies we propose for Pareto-aware search draw on well-established principles from the EMO literature. For example, our diversity-filtering selection is motivated by the diversity-preserving mechanisms in NSGA-II \cite{deb2002fast}. Furthermore, we evaluate fronts with the hypervolume indicator that SMS-EMOA~\cite{beume2007sms} uses for selection, although we do not use it to guide search.
We adapt the diversity principle, not the exact mechanisms, to reflective prompt evolution.


\section{Methodology: \mogepa{}} \label{sec:method}
\label{sec:methodology}

\subsection{Problem Formulation}
\label{sec:problem_formulation}

Following MO-CAPO \cite{bussing2026mocapo}, we formulate prompt optimization as a multi-objective optimization problem in which a textual prompt is evaluated according to multiple potentially competing objectives. Let $\mathcal{C}_t$ denote the set of candidate prompts available at optimization iteration $t$. For each candidate $p \in \mathcal{C}_t$, performance
$f_{\mathrm{perf}}(p;D)$ is the average task score of the candidate $p$ on dataset \(D\), and $f_{\mathrm{cost}}(p;D)$ measures inference cost.
With task model $m$, one call on input $x$ costs:
\begin{equation}
c_m(p,x)=w^{\mathrm{in}}_m \mathrm{tok}^{\mathrm{in}}_m(p,x)+w^{\mathrm{out}}_m \mathrm{tok}^{\mathrm{out}}_m(p,x),
\end{equation} 
and
\begin{equation}
f_{\mathrm{cost}}(p;D)=\frac{1}{|D|}\sum_{x\in D}c_m(p,x),
\end{equation}
where, \(\mathrm{tok}^{\mathrm{in}}_m\) counts the tokens of the instruction and task input and \(\mathrm{tok}^{\mathrm{out}}_m\) those of the model output, both with $m$'s tokenizer and without the chat template. We use MO-CAPO's prices in USD per million tokens, \((w^{\mathrm{in}},w^{\mathrm{out}})=(0.11,0.41)\) for Qwen3-30B, and \((0.08,0.32)\) for Mistral-3.2-24B, so a cost of 53.19 means USD 53.19 per one million task calls with that prompt. Reflection (mutation) calls are not part of the cost objective, and as in MO-CAPO~\cite{bussing2026mocapo}, the 7.5M-token budget counts only the task model's input and output tokens.

Cost is negated so that both objectives are formulated as maximization objectives.
We define a maximization objective vector:
\begin{equation}
f(p;D)=[f_{\mathrm{perf}}(p;D),-f_{\mathrm{cost}}(p;D)]
\label{eq:objectives}
\end{equation}

For two candidates $p$ and $q$, $p$ dominates $q$, denoted by $p \succ q$, if $p$ is at least as good as $q$ on every objective and strictly better on at least one objective.  Unless stated otherwise, dominance uses the objectives of Eq.~\eqref{eq:objectives} on the training set $D_{\mathrm{train}}$. The Pareto set of the candidate pool at iteration $t$ is therefore:
\begin{equation}
    \mathcal{P}_t =
    \left\{
    p \in \mathcal{C}_t \; \middle| \;
    \nexists q \in \mathcal{C}_t : q \succ p
    \right\}
    \label{eq:pareto}
\end{equation}

\subsection{Multi-Objective GEPA}

\label{sec:mo_gepa}

\mogepa{} extends GEPA's reflective evolutionary prompt optimization framework \cite{agrawal2025gepa} while preserving its core reflection and textual mutation process. In each iteration, an existing candidate is selected as a parent and passed to the reflective mutation mechanism, which uses execution feedback to propose a new textual prompt. The child is subsequently evaluated on the same minibatch of tasks, and if accepted, then on the full training set, and then added to the candidate population, i.e., the set of all accepted prompts.

The key modification introduced by \mogepa{} is the integration of explicit Pareto-aware criteria into candidate selection. Rather than reducing the multiple objectives to a predefined scalar preference, \mogepa{} uses Pareto dominance and additional diversity-oriented criteria to determine which candidate solutions should guide subsequent mutations. 
We investigate two variants of \mogepa{}. The first, \textbf{Pareto-based} (P-MO-GEPA), provides a direct Pareto-based baseline without explicit diversity filtering. The second, \textbf{Diversity-Aware} (D-MO-GEPA), augments Pareto-based search with a diversity-aware archive that restricts parent selection to a diverse subset of discovered solutions.

\subsubsection{Pareto-Based \mogepa{}}
\label{sec:p4-pareto}

This variant provides the baseline implementation of \mogepa{} without an explicit archive. The GEPA reflection and mutation mechanism is retained, while candidate acceptance and parent selection are performed using the two objectives defined in Eq.~\eqref{eq:objectives}.

\paragraph{Minibatch acceptance.}
Let $p$ denote the selected parent and $p'$ the child generated by reflective mutation. The parent and child are first compared on the reflection minibatch using their two-dimensional objective vectors. The child is accepted if it either dominates its parent or is non-dominated with respect to its parent:
\begin{equation}
    p' \text{ is accepted}
    \iff
    \neg(p \succ p').
\end{equation}
Thus, a child that improves one objective while degrading the other can be retained as a valid trade-off. The child is rejected only when the parent dominates it. This differs from the scalar-improvement criterion of single-objective GEPA \cite{agrawal2025gepa} because acceptance does not require the child to improve a single aggregated score.

\paragraph{Candidate pool.}
Once accepted on the reflection minibatch, the child is evaluated on the full training set and added to the candidate pool. P-MO-GEPA does not apply distance-based filtering to accepted candidates. Consequently, the pool retains the complete history of accepted solutions, including multiple nearby trade-offs.

\paragraph{Pareto-aware parent selection.}
At each parent-selection step, we compute the Pareto set $\mathcal{P}_t$ of Eq.~\eqref{eq:pareto} from the candidates' full training-set performance and cost, and sample the next parent uniformly from it.

This mechanism differs from GEPA's existing objective-frontier candidate-selection strategy. GEPA constructs an objective-wise frontier by retaining candidates that achieve the best value for individual frontier dimensions and samples among those candidates with probability proportional to the number of frontier dimensions on which they are best \cite{agrawal2025gepa}. In contrast, P-MO-GEPA considers the complete non-dominated set. Consequently, an intermediate trade-off can be selected even when it is not the best candidate on either individual objective.

\subsubsection{Diversity-Aware \mogepa{}}
\label{sec:p6-diversity}

D-MO-GEPA extends P-MO-GEPA with an explicit diversity-aware archive. The minibatch acceptance criterion and candidate-pool construction remain unchanged from Pareto-based. In particular, every child that is accepted on the reflection minibatch is evaluated on the full training set and retained in the candidate pool. In addition to the complete candidate pool, D-MO-GEPA maintains a smaller \emph{archive} designed to preserve a diverse subset of promising solutions. Parent selection is performed from this archive rather than directly from the complete candidate pool.

\paragraph{Archive update.}
After a newly accepted child $p'$ has been evaluated on the full training set, it is compared with the current archive. The child is not added if an existing archive member dominates it. If the child dominates one or more archive members, those members are removed from the archive and the child becomes eligible for insertion. Finally, to preserve diversity, the child is not archived if its nearest archive member is closer than a predefined threshold $\epsilon$.

Formally, letting $d(\cdot,\cdot)$ denote the root-mean-square distance between normalized objectives $\hat f_k$ (defined below):
\begin{equation}
d(p,q)=\sqrt{\tfrac{1}{2}\textstyle\sum_{k\in\{\mathrm{perf},\mathrm{cost}\}}\big(\hat f_k(p)-\hat f_k(q)\big)^2},
\end{equation}
and $\epsilon = 0.05$, a candidate is eligible for insertion when:
\begin{equation}
    \nexists q \in \mathcal{A}_t : q \succ p'
    \quad\text{and}\quad
    \min_{q \in \mathcal{A}_t} d(p',q) \geq \epsilon,
\end{equation}
where $\mathcal{A}_t$ denotes the archive at iteration $t$. Each objective is min-max normalized to $\hat f_k \in [0,1]$ using its minimum and maximum over the updated training-set Pareto front of the candidate pool (including the new candidate), so the scale adapts as the front expands. The distance threshold therefore controls the minimum separation between archived solutions relative to the current extent of the front (archive members are not re-checked as the front widens). Admission is greedy, so the archive depends on the order in which candidates are evaluated.

\paragraph{Parent selection.}
Unlike P-MO-GEPA, which samples parents uniformly from the complete training-set Pareto front of the candidate pool, D-MO-GEPA samples parents uniformly from the archive:
\begin{equation}
    p_t \sim \mathcal{A}_t.
\end{equation}
The archive therefore acts as a diversity-aware memory of promising regions of the objective space and influences which solutions are subsequently exposed to reflective mutation.

This design is inspired by established diversity-preservation mechanisms in evolutionary multi-objective optimization. In particular, NSGA-II \cite{deb2002fast} uses crowding distance to preserve solution diversity along the Pareto front, while hypervolume-based approaches such as SMS-EMOA \cite{beume2007sms} explicitly incorporate the contribution of individual solutions to dominated hypervolume during selection. We adapt the underlying principle of diversity preservation to reflective textual optimization by maintaining a spatially separated archive of prompt candidates.

\subsection{Training Pareto Front and Test Evaluation}
\label{sec:evaluation_protocol}

To separate optimization from final performance assessment, we distinguish the candidate pool, the training-set Pareto front, and the diversity-aware archive. The full training-set Pareto front is the Pareto set of Eq.~\eqref{eq:pareto} over the final candidate pool.
For the final evaluation, we evaluate every member of this training-set Pareto front on the held-out test set. This protocol is used for both Pareto-based and Diversity-aware variants so that the final evaluation set is determined independently of the parent-selection mechanism. In Pareto-based, parent selection and final evaluation therefore operate on the same Pareto set. In Diversity-aware, diversity affects the search trajectory through archive-based parent selection, and we evaluate two fronts from the same run on the test set: the archive front, reported as D-MO-GEPA (A), and the full candidate-pool training Pareto front, reported as D-MO-GEPA (P). This distinction is important since the archive is a search-time diversity mechanism rather than a restriction on the final Pareto front. A candidate may belong to the full training-set Pareto front but not enter the archive because it was too close to an existing archive member. Conversely, an archived candidate may become dominated by a candidate that remains in the candidate pool. Consequently, the archive and the final training-set Pareto front are not necessarily identical.

For reporting a single best-performing solution, we select the candidate with the highest training-set performance on the reported front, i.e., the full training-set Pareto front for P-MO-GEPA and D-MO-GEPA (P), and the archive for D-MO-GEPA (A), breaking ties by lower training cost, and report its test-set performance. This selection is performed only after optimization and does not influence the optimization process.

\section{Experimental Setup} \label{sec:exp}
\label{sec:experimental_setup}

\paragraph{Models and Tasks.}
We conduct our experiments using two open-weight LLMs with different sizes and architectures: Qwen3-30B (Qwen3-30B-A3B-Instruct-2507)~\cite{qwen3} and Mistral-3.2-24B (Mistral-Small-3.2-24B-Instruct-2506)~\cite{mistral}. We employ the same model for prompt alteration and evaluation. To cover a diverse range of tasks and compare our results with others, three datasets were used that are different in domain and reasoning complexity: (1) AG News (4-class topic classification) \cite{zhang2015character}, (2) GSM8K (grade school math word problems) \cite{cobbe2021}, (3) Subj (binary subjectivity classification) \cite{pang-lee-2004-sentimental}. For each dataset, we split the data into two subsets: a training (development) set of 300 instances for the optimization process, and a held-out test set of 500 instances to evaluate the generalization of the optimized prompts. For each task in the datasets, the optimizer jointly maximizes task performance and minimizes inference cost (with cost negated, Eq.~\eqref{eq:objectives}).

\paragraph{Baselines and variants.}
We compare P-MO-GEPA and D-MO-GEPA, with MO-CAPO~\cite{bussing2026mocapo} and NSGA-II-PO (a variant of NSGA-II \cite{deb2002fast} for prompt optimization) \cite{bussing2026mocapo}, as SOTA multi-objective prompt optimizers, and with the initial prompts and the single-objective optimizers CAPO~\cite{zehle2025capo} and EvoPromptGA~\cite{guo2024connecting}. We also compare with single-objective GEPA, which optimizes task performance only. MO-CAPO \cite{bussing2026mocapo} reported GEPA's results with its default reflection prompt; to keep the reflection step comparable to \mogepa{}, we instead run single-objective GEPA with the \mogepa{} reflection prompt restricted to accuracy (no cost scores and no request for concise instructions; both prompts are in the supplementary material),
with the same task model, budget, data splits, and seed instruction as \mogepa{}.
Finally, we report Naive-MO-GEPA, a scalarized multi-objective configuration of GEPA~\cite{agrawal2025gepa}: it keeps GEPA's built-in objective-oriented frontier parent selection and accepts a child only if it strictly improves the cost-aware scalar score $s(p) = 0.5\,f_{\mathrm{perf}}(p) + 0.5\,(1-\hat{c}(p))$ on the reflection minibatch, where $\hat{c}$ is the cost min-max normalized with fixed per model--dataset bounds~\cite{bussing2026mocapo}; it uses the same reflection prompt and budget as \mogepa{}. We call it naive since it scalarizes the objectives with fixed weights instead of using Pareto dominance. 

\paragraph{Optimization protocol.}

NSGA-II-PO and MO-CAPO use ten initial instructions, whereas single-objective GEPA, \mogepa{}, and Naive-MO-GEPA start from the first of the same ten instructions. Initial instructions and task descriptions are taken from the pools provided by CAPO \cite{zehle2025capo} for the original datasets. For each seed, all methods use the same training and test splits. All methods are evaluated under comparable optimization budgets. Since reflective prompt optimization is stochastic (stochastic components of algorithms, sampling, and dataset partitioning), we perform independent optimization runs with three independent seeds (42, 43, 44), and use MO-CAPO's released baseline runs for the same three seeds.
The temperature both for task and meta models is 0.1 with top-p 0.9. The reflection minibatch size is set to 3, and the Diversity-aware \mogepa{} uses Nearest-Neighbor archive admission with distance threshold \(\epsilon=0.05\) in the normalized objective distance. 
A fixed budget of $7.5 \times 10^6$ task-model tokens is applied to all algorithms under evaluation.

\begin{table*}[t]
\centering
\caption{Results for multi-objective prompt optimizers at the 7.5M token budget.
nR2 $\downarrow$; HV$_{opt}$/$\mathrm{HV}_{pes}$ $\uparrow$; Gap $\downarrow$.
HV is computed after model-dataset normalization with reference point $r = (1.1, 1.1)$, so values can exceed 1.0.
Normalization bounds come from the methods in this table.
Naive-MO-GEPA is the scalarized GEPA baseline. Bold indicates the best value per model--dataset.}
\label{tab:mogepa_table1}
\small
\setlength{\tabcolsep}{2pt}
\renewcommand{\arraystretch}{0.9}
\begin{adjustbox}{max width=\textwidth}
\begin{tabular}{ll cccc cccc cccc}
\toprule
\multirow{2}{*}{\rotatebox[origin=c]{90}{\textbf{\tiny Model}}} & \multirow{2}{*}{\textbf{Optimizer}} & \multicolumn{4}{c}{\textbf{GSM8K}} & \multicolumn{4}{c}{\textbf{Subj}} & \multicolumn{4}{c}{\textbf{AG News}} \\
\cmidrule(lr){3-6} \cmidrule(lr){7-10} \cmidrule(lr){11-14}
&  & nR2 $\downarrow$ & HV$_{opt}$ $\uparrow$ & HV$_{pes}$ $\uparrow$ & Gap $\downarrow$ & nR2 $\downarrow$ & HV$_{opt}$ $\uparrow$ & HV$_{pes}$ $\uparrow$ & Gap $\downarrow$ & nR2 $\downarrow$ & HV$_{opt}$ $\uparrow$ & HV$_{pes}$ $\uparrow$ & Gap $\downarrow$ \\
\midrule
\multirow{7}{*}{\rotatebox[origin=c]{90}{Mistral-3.2-24B}} & Initial Prompts & $0.422_{\pm.008}$ & $0.286_{\pm.012}$ & $0.286_{\pm.012}$ & $\mathbf{0.000}_{\pm.000}$ & $0.146_{\pm.026}$ & $0.865_{\pm.056}$ & $0.865_{\pm.056}$ & $\mathbf{0.000}_{\pm.000}$ & $0.275_{\pm.043}$ & $0.553_{\pm.087}$ & $0.553_{\pm.087}$ & $\mathbf{0.000}_{\pm.000}$ \\
\cdashline{2-14}
 & NSGA-II-PO & $0.291_{\pm.018}$ & $0.507_{\pm.033}$ & $0.498_{\pm.037}$ & $0.009_{\pm.008}$ & $0.078_{\pm.009}$ & $1.059_{\pm.029}$ & $1.045_{\pm.032}$ & $0.014_{\pm.020}$ & $0.322_{\pm.065}$ & $0.480_{\pm.110}$ & $0.434_{\pm.131}$ & $0.046_{\pm.045}$ \\
 & MO-CAPO & $0.287_{\pm.015}$ & $0.515_{\pm.030}$ & $0.510_{\pm.027}$ & $0.005_{\pm.005}$ & $0.081_{\pm.009}$ & $1.066_{\pm.034}$ & $1.060_{\pm.040}$ & $0.005_{\pm.006}$ & $0.330_{\pm.035}$ & $0.475_{\pm.074}$ & $0.308_{\pm.243}$ & $0.168_{\pm.267}$ \\
 & Naive-MO-GEPA & $0.086_{\pm.019}$ & $1.018_{\pm.062}$ & $0.989_{\pm.063}$ & $0.029_{\pm.038}$ & $\mathbf{0.044}_{\pm.006}$ & $\mathbf{1.138}_{\pm.014}$ & $\mathbf{1.128}_{\pm.010}$ & $0.010_{\pm.008}$ & $0.207_{\pm.006}$ & $\mathbf{0.852}_{\pm.090}$ & $0.650_{\pm.012}$ & $0.202_{\pm.097}$ \\
 & P-MO-GEPA & $0.083_{\pm.021}$ & $1.029_{\pm.065}$ & $1.017_{\pm.058}$ & $0.012_{\pm.011}$ & $0.046_{\pm.010}$ & $1.116_{\pm.039}$ & $1.088_{\pm.036}$ & $0.028_{\pm.040}$ & $\mathbf{0.205}_{\pm.037}$ & $0.746_{\pm.055}$ & $\mathbf{0.702}_{\pm.085}$ & $0.045_{\pm.030}$ \\
 & D-MO-GEPA (A) & $\mathbf{0.079}_{\pm.009}$ & $1.033_{\pm.026}$ & $\mathbf{1.021}_{\pm.046}$ & $0.013_{\pm.021}$ & $0.048_{\pm.010}$ & $1.099_{\pm.033}$ & $1.089_{\pm.051}$ & $0.011_{\pm.018}$ & $0.208_{\pm.040}$ & $0.760_{\pm.127}$ & $0.693_{\pm.082}$ & $0.067_{\pm.086}$ \\
 & D-MO-GEPA (P) & $0.080_{\pm.009}$ & $\mathbf{1.036}_{\pm.028}$ & $1.016_{\pm.043}$ & $0.020_{\pm.016}$ & $0.049_{\pm.010}$ & $1.100_{\pm.033}$ & $1.083_{\pm.049}$ & $0.017_{\pm.016}$ & $0.208_{\pm.040}$ & $0.760_{\pm.127}$ & $0.693_{\pm.082}$ & $0.067_{\pm.086}$ \\
\cmidrule{2-14}
\multirow{7}{*}{\rotatebox[origin=c]{90}{Qwen3-30B}} & Initial Prompts & $0.418_{\pm.012}$ & $0.294_{\pm.017}$ & $0.294_{\pm.017}$ & $\mathbf{0.000}_{\pm.000}$ & $0.286_{\pm.067}$ & $0.564_{\pm.143}$ & $0.564_{\pm.143}$ & $\mathbf{0.000}_{\pm.000}$ & $0.272_{\pm.020}$ & $0.602_{\pm.039}$ & $0.588_{\pm.044}$ & $\mathbf{0.014}_{\pm.012}$ \\
\cdashline{2-14}
 & NSGA-II-PO & $0.378_{\pm.009}$ & $0.333_{\pm.009}$ & $0.333_{\pm.009}$ & $\mathbf{0.000}_{\pm.000}$ & $0.107_{\pm.031}$ & $0.948_{\pm.069}$ & $0.932_{\pm.090}$ & $0.016_{\pm.023}$ & $\mathbf{0.182}_{\pm.020}$ & $\mathbf{0.791}_{\pm.060}$ & $\mathbf{0.747}_{\pm.027}$ & $0.043_{\pm.042}$ \\
 & MO-CAPO & $0.376_{\pm.010}$ & $0.344_{\pm.019}$ & $0.341_{\pm.022}$ & $0.004_{\pm.004}$ & $0.102_{\pm.007}$ & $0.951_{\pm.018}$ & $0.945_{\pm.025}$ & $0.006_{\pm.007}$ & $0.195_{\pm.027}$ & $0.773_{\pm.065}$ & $0.670_{\pm.085}$ & $0.104_{\pm.134}$ \\
 & Naive-MO-GEPA & $0.078_{\pm.013}$ & $1.076_{\pm.020}$ & $1.072_{\pm.020}$ & $0.003_{\pm.002}$ & $\mathbf{0.058}_{\pm.012}$ & $\mathbf{1.088}_{\pm.039}$ & $\mathbf{1.081}_{\pm.043}$ & $0.008_{\pm.005}$ & $0.205_{\pm.031}$ & $0.760_{\pm.060}$ & $0.739_{\pm.070}$ & $0.021_{\pm.016}$ \\
 & P-MO-GEPA & $0.078_{\pm.020}$ & $\mathbf{1.084}_{\pm.022}$ & $1.069_{\pm.012}$ & $0.015_{\pm.015}$ & $0.092_{\pm.107}$ & $0.997_{\pm.256}$ & $0.996_{\pm.256}$ & $\mathbf{0.000}_{\pm.000}$ & $0.222_{\pm.041}$ & $0.725_{\pm.047}$ & $0.692_{\pm.084}$ & $0.034_{\pm.042}$ \\
 & D-MO-GEPA (A) & $\mathbf{0.073}_{\pm.012}$ & $1.067_{\pm.030}$ & $1.059_{\pm.044}$ & $0.008_{\pm.014}$ & $0.061_{\pm.025}$ & $1.074_{\pm.062}$ & $1.069_{\pm.069}$ & $0.004_{\pm.007}$ & $0.208_{\pm.028}$ & $0.762_{\pm.065}$ & $0.711_{\pm.052}$ & $0.051_{\pm.040}$ \\
 & D-MO-GEPA (P) & $\mathbf{0.073}_{\pm.012}$ & $1.080_{\pm.021}$ & $\mathbf{1.077}_{\pm.023}$ & $0.003_{\pm.003}$ & $0.063_{\pm.022}$ & $1.078_{\pm.055}$ & $1.070_{\pm.053}$ & $0.009_{\pm.010}$ & $0.208_{\pm.028}$ & $0.762_{\pm.065}$ & $0.711_{\pm.052}$ & $0.050_{\pm.040}$ \\
\bottomrule
\end{tabular}
\end{adjustbox}
\end{table*}

\paragraph{Evaluation metrics.}
Following MO-CAPO~\cite{bussing2026mocapo}, we evaluate each reported training front on the test set with three metrics. Noisy $R^2$ (nR2), optimistic and pessimistic hypervolume (HV$_{opt}$ and HV$_{pes}$), and the approximation gap. The nR2 metric evaluates the quality of a Pareto-front approximation across a range of user preferences using a utility function over evenly spaced preference vectors; lower values indicate better performance~\cite{branke2025performance}. The optimistic and pessimistic hypervolume metrics provide complementary estimates of Pareto-front quality under favorable and conservative assumptions about generalization from training to test data, respectively~\cite{feurer-ida23a}. The approximation gap quantifies the difference between these estimates and therefore captures the uncertainty associated with the generalization of the discovered Pareto front~\cite{feurer-ida23a}. Higher HV$_{opt}$ and HV$_{pes}$, and lower nR2 and approximation gap, indicate better performance. Unless otherwise stated, reported results are aggregated across three independent runs and presented as mean $\pm$ standard deviation.


All nR2 and HV values are computed after affine normalization with one set of bounds per model--dataset cell, built only from the methods reported in Table~\ref{tab:mogepa_table1}. We take MO-CAPO's published bounds, which cover the incumbent solutions of their released Initial Prompts, NSGA-II-PO, and MO-CAPO runs, and widen these bounds with the training and test objectives of the reported fronts of our \mogepa{} variants and Naive-MO-GEPA. Methods that are not in Table~\ref{tab:mogepa_table1} (CAPO, EvoPromptGA, single-objective GEPA, and MO-CAPO's ablation runs) therefore do not change its scale, and every normalized point in the table lies in $[0,1]^2$. 

\section{Results \& Analysis} \label{sec:result}

We follow the evaluation protocol of MO-CAPO~\cite{bussing2026mocapo}. For comparability, we (i) use the normalization bounds described above, which cover every point in Table~\ref{tab:mogepa_table1} and so avoid the out-of-range nR2 and HV values that MO-CAPO's published bounds give for \mogepa{}'s cheaper and more accurate prompts, and (ii) report the single-objective baselines (CAPO, EvoPromptGA, and single-objective GEPA) only in Table~\ref{tab:mogepa_table2}, since each returns a single final prompt rather than a front.


\subsection{RQ1: Does Pareto-aware reflective search improve Pareto-front quality?}
Table~\ref{tab:mogepa_table1} shows that \mogepa{} improves the discovered accuracy--cost fronts over prior multi-objective prompt optimizers. Each of the three \mogepa{} fronts (P-MO-GEPA, D-MO-GEPA (A), and D-MO-GEPA (P)) has a lower nR2 and higher HV$_{opt}$ and HV$_{pes}$ than both MO-CAPO and NSGA-II-PO in five of the six model--dataset settings; only on Qwen3-30B AG News does a baseline lead, with NSGA-II-PO achieving the best results on all three metrics. Outside GSM8K, the largest gains are on Mistral-3.2-24B AG News, where D-MO-GEPA (A) reaches nR2 0.208 and HV$_{pes}$ 0.693 against 0.322 and 0.434 for the stronger baseline, NSGA-II-PO, and on Qwen3-30B Subj, with nR2 0.061 and HV$_{pes}$ 1.069 against 0.102 and 0.945 for MO-CAPO. On GSM8K, D-MO-GEPA (A)'s HV$_{pes}$ is about twice MO-CAPO's with Mistral-3.2-24B (1.021 versus 0.510) and three times with Qwen3-30B (1.059 versus 0.341). 
Run by run (same seed, hence same data split), D-MO-GEPA (A) has a lower nR2 than MO-CAPO in 16 of the 18 runs and a higher HV$_{pes}$ in 17 (15 and 16 against NSGA-II-PO), and with MO-CAPO's published bounds every \mogepa{} front still beats both baselines on all three metrics in the same five settings (more details in the supplementary material). A small HV gap means the training trade-offs carry over to the test set. In Table~\ref{tab:mogepa_table1}, the gap is smallest, or tied smallest, for the Initial Prompts in every setting, as they are not optimized on the training set; among the optimizers no method has the smallest gap in every setting, and the gaps of the \mogepa{} fronts stay at or below 0.067, close to NSGA-II-PO (at most 0.046) and below the largest gaps of MO-CAPO (0.168) and Naive-MO-GEPA (0.202), both on Mistral-3.2-24B AG News.


Against the scalarized Naive-MO-GEPA baseline, front quality in Table~\ref{tab:mogepa_table1} is comparable: comparing the best \mogepa{} front with Naive-MO-GEPA in each of the table's 18 metric--setting cells (three metrics, six settings), \mogepa{} is ahead in nine and Naive-MO-GEPA in nine. \mogepa{} fronts are best on GSM8K for both models on all three metrics, but by at most 0.032, within one standard deviation, and on nR2 (0.205 versus 0.207) and HV$_{pes}$ (0.702 versus 0.650) for Mistral-3.2-24B on AG News. Naive-MO-GEPA is best on Subj for both models and on HV$_{opt}$ for Mistral-3.2-24B on AG News; on Qwen3-30B AG News, where NSGA-II-PO is best, Naive-MO-GEPA is ahead of the \mogepa{} fronts on nR2 and HV$_{pes}$ and D-MO-GEPA on HV$_{opt}$, all within 0.03. P-MO-GEPA's selected prompt is cheaper than Naive-MO-GEPA's in all six settings of Table~\ref{tab:mogepa_table2}, with accuracy within 0.01 in five of them, and D-MO-GEPA (A)'s selected prompt stays non-dominated within its own front on the test set in 12 of 18 runs (Table~\ref{tab:mogepa_front_diagnostics}) versus 6 for Naive-MO-GEPA (more details in the supplementary material).

Within \mogepa{}, adding the diversity archive (D-MO-GEPA (A) versus P-MO-GEPA) improves nR2, HV$_{opt}$, and HV$_{pes}$ in four of six settings each (Table~\ref{tab:mogepa_table1}), and gives equal or higher Table~\ref{tab:mogepa_table2} accuracy in five, although its selected prompt is more expensive in four settings and its HV gap is larger in four, so the archive changes front quality little and in both directions. Its primary benefit is compactness: compared with D-MO-GEPA (P), the full candidate-pool front of the same runs, it keeps 36\% fewer prompts (9.1 versus 14.2 per run on average), while preserving 99.2\% of the full front's training-set hypervolume on average (at least 96.1\%). Thus, the archive substantially reduces the number of candidates while retaining nearly all of the objective-space coverage, and its nR2 in Table~\ref{tab:mogepa_table1} is equal or lower in all six settings and its hypervolumes differ by at most 0.018.
\subsection{RQ2: Do the resulting fronts contain useful accuracy--cost trade-offs?}

Most front prompts are usable trade-offs: on average over the 18 runs, 7.0 of the archive's 9.1 prompts stay non-dominated on the test set (means of the D-MO-GEPA (A) Test-Pareto Survivors and Train-front Size columns of Table~\ref{tab:mogepa_front_diagnostics}). Table~\ref{tab:mogepa_table2} then evaluates the prompt selected by maximum training accuracy from each reported front. Importantly, prompt selection uses only training-set performance; the test set is used exclusively to evaluate the selected prompts, without influencing the selection process. The closest reference is single-objective GEPA, which optimizes accuracy alone with the same reflection prompt (restricted to accuracy), model, and budget. \mogepa{}'s selected prompts come close to single-objective GEPA' accuracy at a fraction of its inference cost: D-MO-GEPA (A) is within 0.03 accuracy of single-objective GEPA in every setting while being 2.3 to 9.2 times cheaper; the two ends of this range are Mistral-3.2-24B GSM8K (0.947 at 62.37 versus 0.950 at 144.05) and Mistral-3.2-24B Subj (0.883 at 9.78 versus 0.907 at 89.98). This cost measures the average cost of task-model inference per 1M task calls; reflection calls during optimization are excluded. On Mistral-3.2-24B AG News, all three \mogepa{} fronts give the most accurate prompt of all methods (0.875) at a cost of 11.87 to 12.40, about one fifth of single-objective GEPA's 58.79, and on Qwen3-30B Subj, D-MO-GEPA (A) is both more accurate (0.912 versus 0.907) and 4.5 times cheaper (16.49 versus 74.95). 
The selected prompts of all three \mogepa{} fronts are also cheaper than those of both single-objective GEPA and MO-CAPO in every setting of Table~\ref{tab:mogepa_table2}, 
and cheaper than single-objective GEPA's in each of the 18 runs (more details in the supplementary material).

In the five settings of Table~\ref{tab:mogepa_table2} other than Mistral-3.2-24B AG News, another method is the most accurate: single-objective GEPA on GSM8K for both models (0.950 and 0.960), CAPO on Mistral-3.2-24B Subj (0.932) and Qwen3-30B AG News (0.900), and Naive-MO-GEPA on Qwen3-30B Subj (0.917). \mogepa{}'s selected prompts are cheaper than these most accurate prompts in every case. The largest accuracy gap is on Mistral-3.2-24B Subj, where D-MO-GEPA (A) reaches 0.883 at a cost of 9.78, versus 0.932 at 23.06 for CAPO, 0.919 at 19.46 for MO-CAPO, and 0.907 at 89.98 for single-objective GEPA. P-MO-GEPA's prompt is the cheapest of all methods on GSM8K for both models and on Qwen3-30B AG News, and the lowest cost on Subj comes from the Initial Prompts, whose accuracy is far lower (0.673 and 0.754).

\begin{table}[t]
\centering
\caption{
Test accuracy and cost for the prompt selected by highest training accuracy at the 7.5M-token budget. For multi-objective methods and the Initial Prompts, selection is performed on the reported training Pareto front, and the selected prompt is then evaluated on the test set. For single-solution baselines, we report the final prompt returned by the optimizer. Cost is the selected prompt's average test-set cost in USD per 1M task calls. Single objective GEPA rows are our runs with the MO-GEPA reflection prompt restricted to accuracy; Initial Prompts, CAPO, EvoPromptGA, NSGA-II-PO, and MO-CAPO are MO-CAPO's released runs. Bold indicates the best accuracy and lowest cost within each model-dataset block.
}
\label{tab:mogepa_table2}
\begin{adjustbox}{width=\columnwidth}
\setlength{\tabcolsep}{2pt}
\renewcommand{\arraystretch}{0.875}
\begin{tabular}{cl cc cc cc}
\toprule
\multirow{2}{*}{\rotatebox{90}{Model}} & \multirow{2}{*}{\textbf{Optimizer}}&
\multicolumn{2}{c}{\textbf{GSM8K}} & \multicolumn{2}{c}{\textbf{Subj}} & \multicolumn{2}{c}{\textbf{AG News}} \\
\cmidrule(lr){3-4} \cmidrule(lr){5-6} \cmidrule(lr){7-8}
 &  & Acc $\uparrow$ & Cost $\downarrow$ & Acc $\uparrow$ & Cost $\downarrow$ & Acc $\uparrow$ & Cost $\downarrow$ \\
\midrule
\multirow{10}{*}{\rotatebox{90}{Mistral-3.2-24B}} & Initial Prompts & $0.463_{\pm.013}$ & $79.92_{\pm.12}$ & $0.673_{\pm.052}$ & $\mathbf{8.50}_{\pm.62}$ & $0.859_{\pm.011}$ & $12.08_{\pm2.12}$ \\
 & CAPO & $0.752_{\pm.020}$ & $101.79_{\pm12.81}$ & $\mathbf{0.932}_{\pm.025}$ & $23.06_{\pm4.16}$ & $0.844_{\pm.023}$ & $19.21_{\pm4.94}$ \\
 & Single obj. GEPA & $\mathbf{0.950}_{\pm.011}$ & $144.05_{\pm7.97}$ & $0.907_{\pm.044}$ & $89.98_{\pm33.29}$ & $0.869_{\pm.023}$ & $58.79_{\pm13.58}$ \\
 & EvoPromptGA & $0.439_{\pm.031}$ & $80.55_{\pm1.65}$ & $0.779_{\pm.008}$ & $9.73_{\pm.60}$ & $0.856_{\pm.016}$ & $\mathbf{11.54}_{\pm1.14}$ \\
\cmidrule{2-8}
 & NSGA-II-PO & $0.743_{\pm.045}$ & $111.42_{\pm24.12}$ & $0.904_{\pm.014}$ & $19.33_{\pm.67}$ & $0.849_{\pm.014}$ & $13.53_{\pm1.46}$ \\
 & MO-CAPO & $0.751_{\pm.036}$ & $96.80_{\pm2.82}$ & $0.919_{\pm.034}$ & $19.46_{\pm1.44}$ & $0.848_{\pm.016}$ & $22.62_{\pm8.75}$ \\
 & Naive-MO-GEPA & $0.938_{\pm.015}$ & $58.18_{\pm19.03}$ & $0.900_{\pm.016}$ & $10.58_{\pm1.36}$ & $0.871_{\pm.006}$ & $14.75_{\pm2.70}$ \\
 & P-MO-GEPA & $0.940_{\pm.003}$ & $\mathbf{53.19}_{\pm2.03}$ & $0.896_{\pm.021}$ & $10.03_{\pm.40}$ & $\mathbf{0.875}_{\pm.010}$ & $12.40_{\pm.91}$ \\
 & D-MO-GEPA (A) & $0.947_{\pm.005}$ & $62.37_{\pm28.37}$ & $0.883_{\pm.010}$ & $9.78_{\pm.26}$ & $\mathbf{0.875}_{\pm.012}$ & $11.87_{\pm.64}$ \\
 & D-MO-GEPA (P) & $0.947_{\pm.006}$ & $64.80_{\pm25.45}$ & $0.881_{\pm.009}$ & $9.77_{\pm.27}$ & $\mathbf{0.875}_{\pm.012}$ & $11.87_{\pm.64}$ \\
\cmidrule{2-8}
\multirow{10}{*}{\rotatebox{90}{Qwen3-30B}} & Initial Prompts & $0.540_{\pm.022}$ & $100.55_{\pm1.17}$ & $0.754_{\pm.044}$ & $\mathbf{10.76}_{\pm.42}$ & $0.850_{\pm.009}$ & $15.51_{\pm1.18}$ \\
 & CAPO & $0.665_{\pm.025}$ & $139.70_{\pm29.97}$ & $0.909_{\pm.033}$ & $37.43_{\pm9.34}$ & $\mathbf{0.900}_{\pm.014}$ & $42.42_{\pm11.27}$ \\
 & Single obj. GEPA & $\mathbf{0.960}_{\pm.007}$ & $159.02_{\pm33.08}$ & $0.907_{\pm.015}$ & $74.95_{\pm23.80}$ & $0.884_{\pm.013}$ & $47.25_{\pm25.89}$ \\
 & EvoPromptGA & $0.537_{\pm.010}$ & $100.44_{\pm1.40}$ & $0.783_{\pm.019}$ & $11.50_{\pm.38}$ & $0.860_{\pm.029}$ & $15.17_{\pm.68}$ \\
\cmidrule{2-8}
 & NSGA-II-PO & $0.657_{\pm.033}$ & $139.87_{\pm29.80}$ & $0.885_{\pm.030}$ & $23.77_{\pm2.30}$ & $0.893_{\pm.010}$ & $31.03_{\pm10.41}$ \\
 & MO-CAPO & $0.662_{\pm.036}$ & $139.41_{\pm30.06}$ & $0.885_{\pm.008}$ & $23.00_{\pm3.16}$ & $0.885_{\pm.009}$ & $39.93_{\pm26.73}$ \\
 & Naive-MO-GEPA & $0.940_{\pm.009}$ & $64.20_{\pm2.56}$ & $\mathbf{0.917}_{\pm.009}$ & $18.76_{\pm4.97}$ & $0.879_{\pm.013}$ & $20.13_{\pm5.50}$ \\
 & P-MO-GEPA & $0.931_{\pm.003}$ & $\mathbf{58.95}_{\pm6.98}$ & $0.884_{\pm.071}$ & $12.02_{\pm2.28}$ & $0.871_{\pm.018}$ & $\mathbf{13.88}_{\pm.87}$ \\
 & D-MO-GEPA (A) & $0.931_{\pm.016}$ & $60.12_{\pm10.42}$ & $0.912_{\pm.025}$ & $16.49_{\pm4.59}$ & $0.877_{\pm.012}$ & $20.12_{\pm1.60}$ \\
 & D-MO-GEPA (P) & $0.936_{\pm.007}$ & $61.53_{\pm8.00}$ & $0.910_{\pm.024}$ & $16.52_{\pm4.56}$ & $0.877_{\pm.012}$ & $20.12_{\pm1.60}$ \\
\bottomrule
\end{tabular}
\end{adjustbox}
\end{table}

\begin{table}[t]
\centering
\caption{\textbf\mogepa{} front diagnostics at the 7.5M-token budget. Train-front Size: prompts in the reported training (development) front. Test-Pareto Survivors: prompts of that front that remain non-dominated in test accuracy and cost. Oracle Pick: the Table~\ref{tab:mogepa_table2} selection rule applied to the survivors only; it uses test data and is a diagnostic upper bound, not a deployable rule. Unfiltered Pick Survival Rate: fraction of the three seeds in which the Table~\ref{tab:mogepa_table2} pick is already test-Pareto (0.33 is one seed). Bold: best value per model-dataset block.}
\label{tab:mogepa_front_diagnostics}
\small
\setlength{\tabcolsep}{3pt}
\begin{adjustbox}{width=\columnwidth}
\begin{tabular}{cll cc cc cc}
\toprule
\multirow{3}{*}{\textbf{\rotatebox{90}{Model}}} & \multirow{3}{*}{\rotatebox{90}{\textbf{Dataset}}} & \multirow{3}{*}{\textbf{Optimizer}} &
\multirow{3}{1.7cm}{\centering Train-front Size} & \multirow{3}{1.7cm}{\centering Test-Pareto Survivors $\uparrow$} &
\multirow{3}{1.4cm}{\centering Oracle Pick Acc $\uparrow$} & \multirow{3}{1.5cm}{\centering Oracle Pick Cost $\downarrow$} &
\multirow{3}{1.6cm}{\centering $\Delta$ Acc (Oracle--Unfiltered)} & \multirow{3}{1.7cm}{\centering Unfiltered Pick Survival Rate $\uparrow$} \\
&&&&& \\
&&&&& \\
\midrule
\multirow{9}{*}{\rotatebox{90}{Mistral-3.2-24B}} & \multirow{3}{*}{\rotatebox{90}{\tiny GSM8K}} & P-MO-GEPA & $19.3_{\pm8.6}$ & $\mathbf{11.7}_{\pm6.7}$ & $0.945_{\pm.002}$ & $\mathbf{52.14}_{\pm2.23}$ & $+0.005$ & $0.33$ \\
 &  & D-MO-GEPA (A) & $10.3_{\pm3.2}$ & $8.7_{\pm4.0}$ & $\mathbf{0.947}_{\pm.005}$ & $62.37_{\pm28.37}$ & $+0.000$ & $\mathbf{1.00}$ \\
 &  & D-MO-GEPA (P) & $15.7_{\pm7.0}$ & $10.0_{\pm5.6}$ & $\mathbf{0.947}_{\pm.005}$ & $62.37_{\pm28.37}$ & $+0.001$ & $0.67$ \\
\cline{3-9}
 & \multirow{3}{*}{\centering \rotatebox{90}{\tiny Subj}} & P-MO-GEPA & $10.0_{\pm2.6}$ & $\mathbf{7.3}_{\pm2.9}$ & $\mathbf{0.896}_{\pm.021}$ & $10.03_{\pm.40}$ & $+0.000$ & $\mathbf{1.00}$ \\
 &  & D-MO-GEPA (A) & $7.3_{\pm3.1}$ & $5.7_{\pm2.9}$ & $0.883_{\pm.010}$ & $\mathbf{9.59}_{\pm.60}$ & $+0.000$ & $0.67$ \\
 &  & D-MO-GEPA (P) & $10.0_{\pm5.3}$ & $5.3_{\pm2.3}$ & $0.883_{\pm.010}$ & $\mathbf{9.59}_{\pm.60}$ & $+0.003$ & $0.67$ \\
\cline{3-9}
 & \multirow{3}{*}{\centering \rotatebox{90}{\tiny AG News}} & P-MO-GEPA & $10.7_{\pm5.5}$ & $5.0_{\pm2.6}$ & $0.879_{\pm.006}$ & $11.58_{\pm.16}$ & $+0.004$ & $\mathbf{0.33}$ \\
 &  & D-MO-GEPA (A) & $10.0_{\pm1.7}$ & $\mathbf{5.7}_{\pm.6}$ & $\mathbf{0.881}_{\pm.015}$ & $\mathbf{11.28}_{\pm.91}$ & $+0.007$ & $\mathbf{0.33}$ \\
 &  & D-MO-GEPA (P) & $10.3_{\pm2.3}$ & $\mathbf{5.7}_{\pm.6}$ & $\mathbf{0.881}_{\pm.015}$ & $\mathbf{11.28}_{\pm.91}$ & $+0.007$ & $\mathbf{0.33}$ \\
\cmidrule{2-9}
\multirow{9}{*}{\rotatebox{90}{Qwen3-30B}} & \multirow{3}{*}{\rotatebox{90}{\tiny GSM8K}} & P-MO-GEPA & $25.7_{\pm4.7}$ & $16.0_{\pm6.1}$ & $\mathbf{0.939}_{\pm.009}$ & $\mathbf{49.22}_{\pm8.40}$ & $+0.008$ & $0.33$ \\
 &  & D-MO-GEPA (A) & $12.0_{\pm.0}$ & $10.7_{\pm.6}$ & $0.931_{\pm.016}$ & $60.12_{\pm10.42}$ & $+0.000$ & $\mathbf{1.00}$ \\
 &  & D-MO-GEPA (P) & $31.3_{\pm4.5}$ & $\mathbf{23.0}_{\pm2.6}$ & $0.936_{\pm.007}$ & $60.16_{\pm10.35}$ & $+0.000$ & $0.67$ \\
\cline{3-9}
 & \multirow{3}{*}{\rotatebox{90}{\tiny Subj}} & P-MO-GEPA & $7.3_{\pm3.5}$ & $5.0_{\pm3.5}$ & $0.884_{\pm.071}$ & $\mathbf{11.64}_{\pm2.75}$ & $+0.000$ & $0.33$ \\
 &  & D-MO-GEPA (A) & $8.7_{\pm1.2}$ & $7.7_{\pm2.1}$ & $0.913_{\pm.023}$ & $15.71_{\pm5.46}$ & $+0.001$ & $\mathbf{0.67}$ \\
 &  & D-MO-GEPA (P) & $11.3_{\pm3.2}$ & $\mathbf{8.3}_{\pm2.3}$ & $\mathbf{0.914}_{\pm.021}$ & $16.49_{\pm4.58}$ & $+0.004$ & $0.33$ \\
\cline{3-9}
 & \multirow{3}{*}{\rotatebox{90}{\tiny AG News}} & P-MO-GEPA & $6.3_{\pm1.2}$ & $\mathbf{4.0}_{\pm1.0}$ & $0.875_{\pm.011}$ & $\mathbf{13.37}_{\pm1.15}$ & $+0.004$ & $0.00$ \\
 &  & D-MO-GEPA (A) & $6.3_{\pm1.2}$ & $3.3_{\pm1.5}$ & $\mathbf{0.883}_{\pm.011}$ & $17.82_{\pm1.99}$ & $+0.006$ & $\mathbf{0.33}$ \\
 &  & D-MO-GEPA (P) & $6.7_{\pm1.5}$ & $3.7_{\pm2.1}$ & $\mathbf{0.883}_{\pm.011}$ & $17.82_{\pm1.99}$ & $+0.006$ & $\mathbf{0.33}$ \\
\bottomrule
\end{tabular}
\end{adjustbox}
\end{table}



\begin{figure*}[t]
    \centering
    \begin{minipage}[b]{0.16\textwidth}
        \centering
        \scriptsize Naive-MO-GEPA \\(Development)\\
        \includegraphics[width=\linewidth]{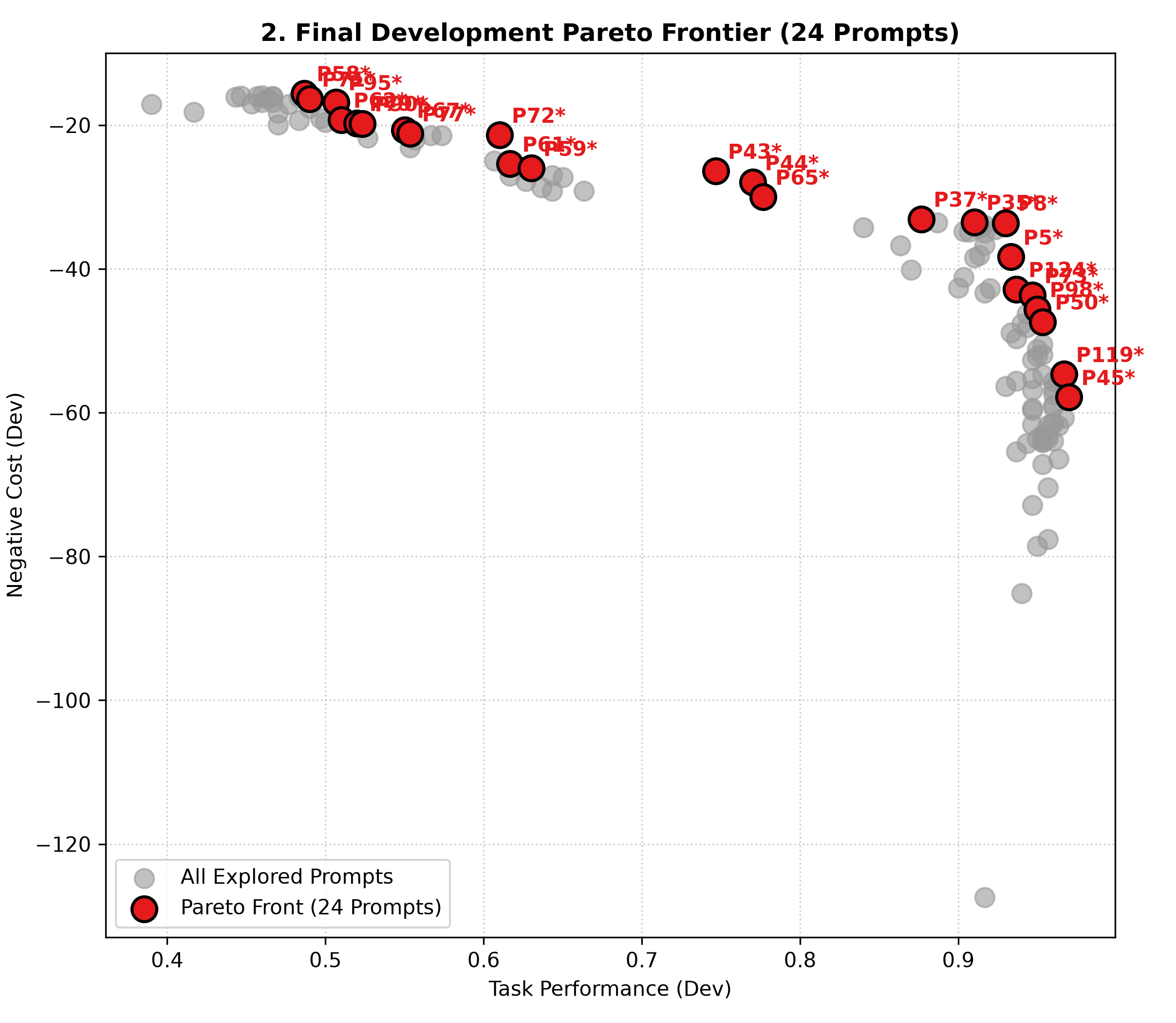}
    \end{minipage}
    \hfill
    \begin{minipage}[b]{0.16\textwidth}
        \centering
        \scriptsize Naive-MO-GEPA \\ (Test)\\
        \includegraphics[width=\linewidth]{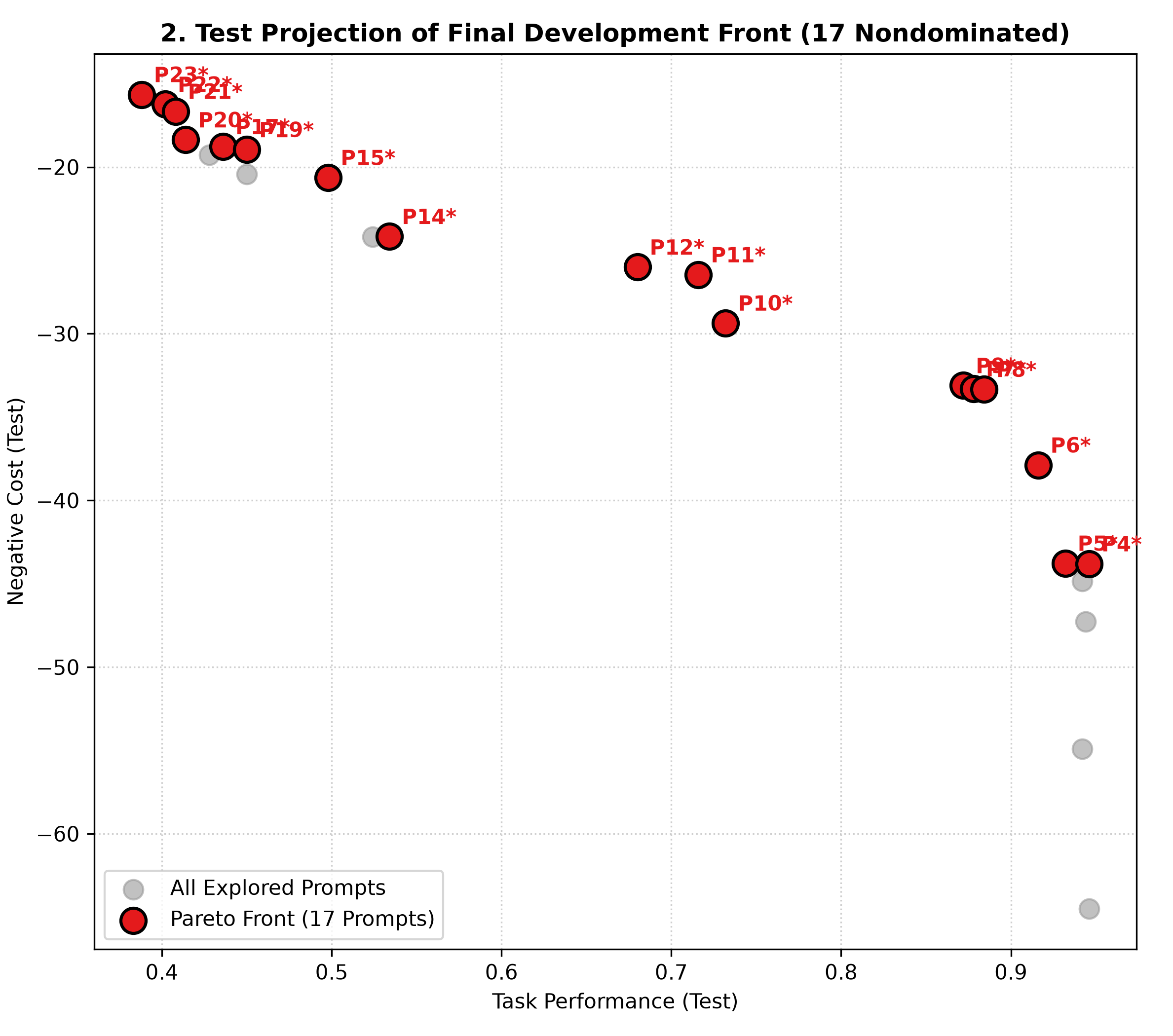}
    \end{minipage}
    \hfill
    \begin{minipage}[b]{0.16\textwidth}
        \centering
        \scriptsize P-MO-GEPA \\(Development)\\
        \includegraphics[width=\linewidth]{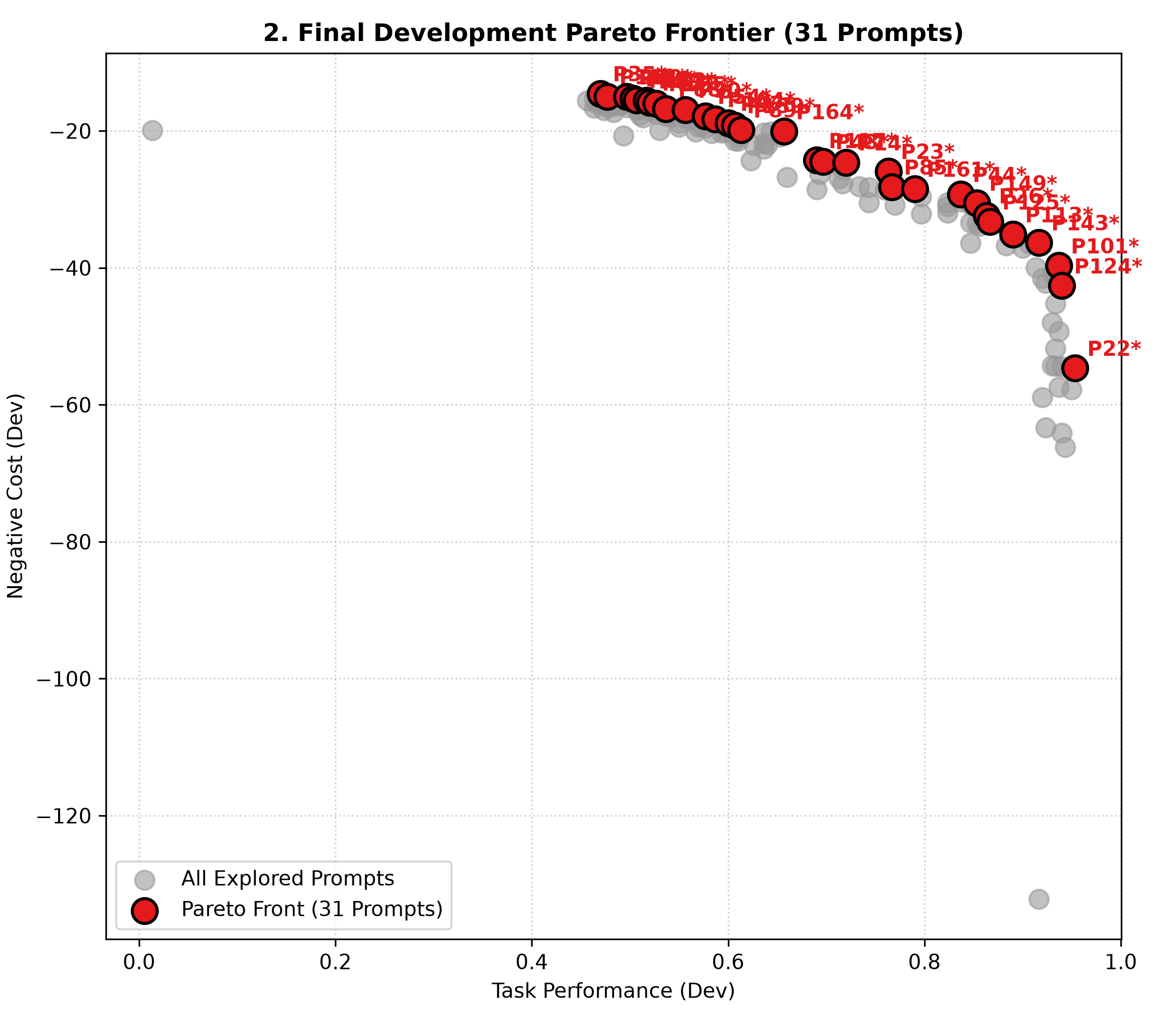}
    \end{minipage}
    \hfill
    \begin{minipage}[b]{0.16\textwidth}
        \centering
        \scriptsize P-MO-GEPA \\(Test)\\
        \includegraphics[width=\linewidth]{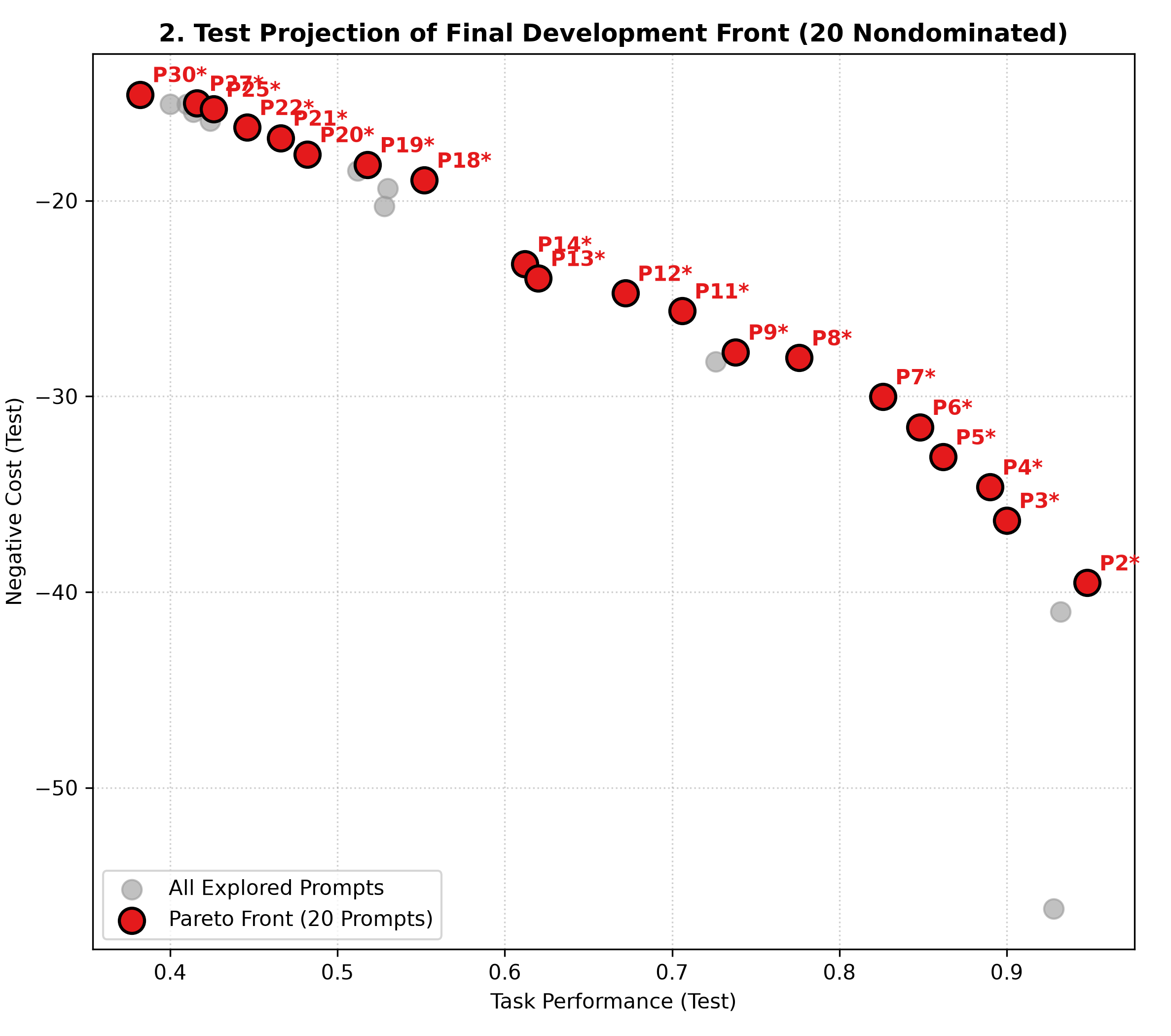}
    \end{minipage}
    \hfill
    \begin{minipage}[b]{0.16\textwidth}
        \centering
        \scriptsize D-MO-GEPA \\(Development)\\
        \includegraphics[width=\linewidth]{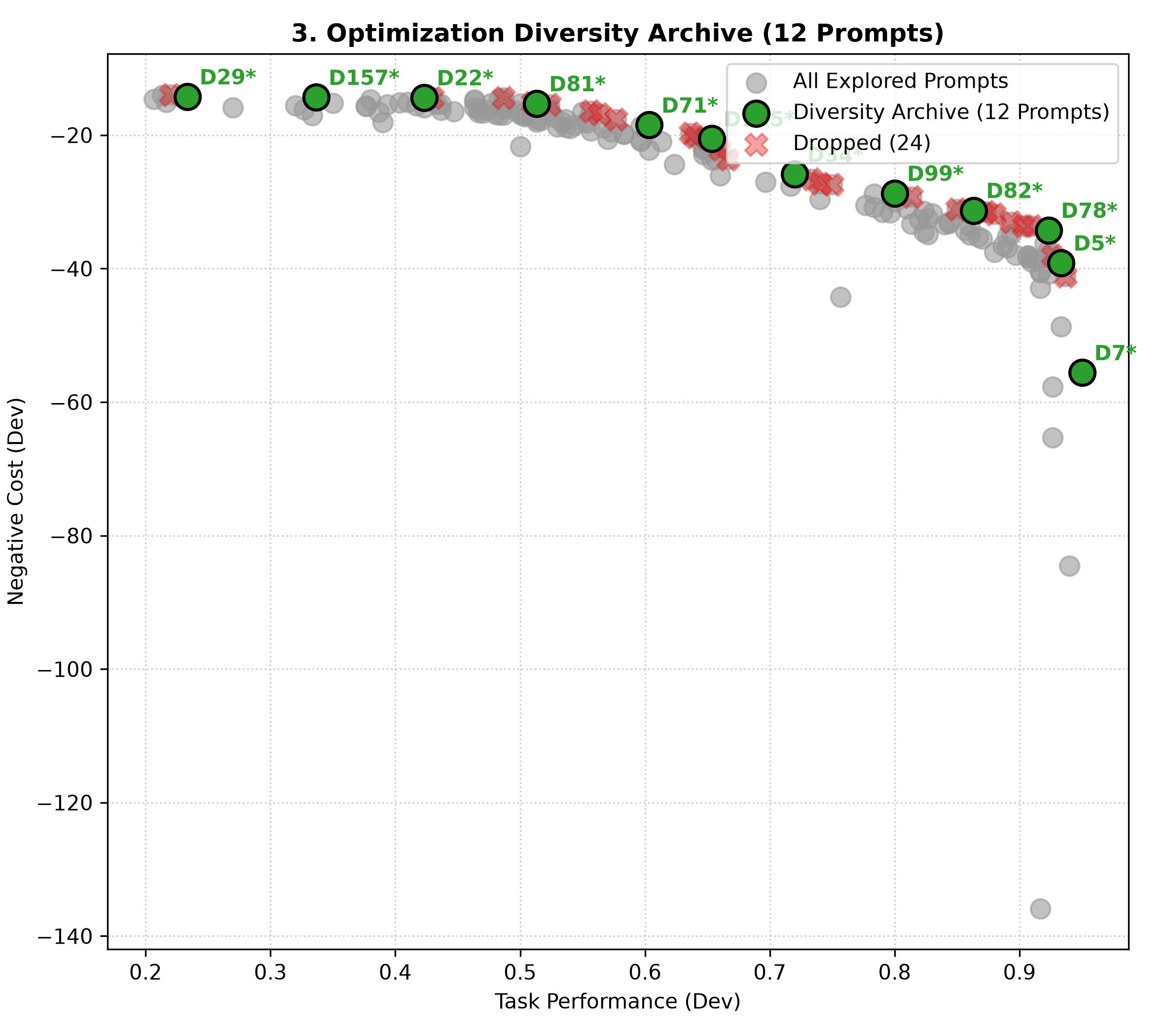}
    \end{minipage}
    \hfill
    \begin{minipage}[b]{0.16\textwidth}
        \centering
        \scriptsize D-MO-GEPA \\(Test)\\
        \includegraphics[width=\linewidth]{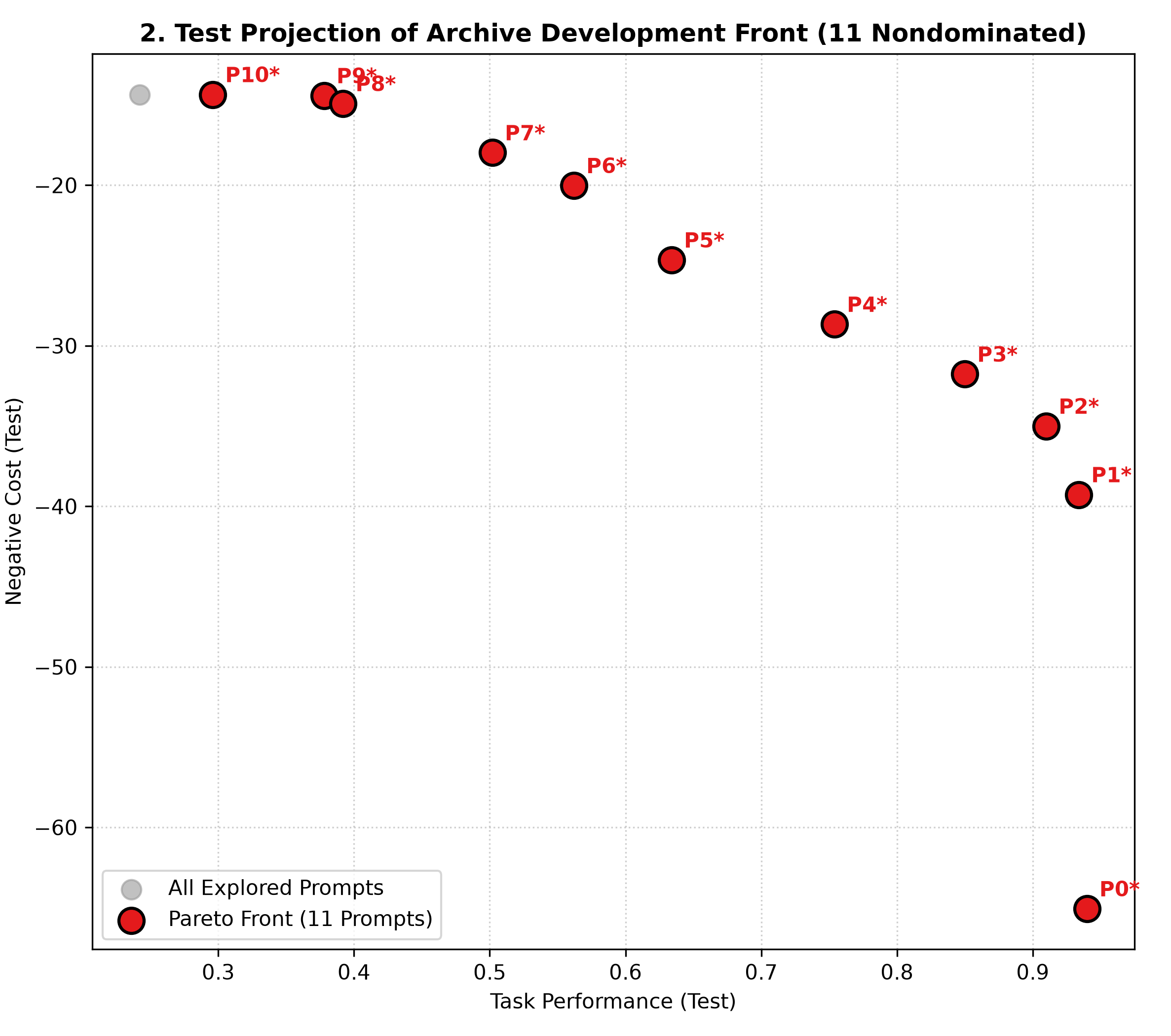}
    \end{minipage}
    
    \caption{Pareto fronts of Naive-MO-GEPA, P-MO-GEPA, and D-MO-GEPA (A) on Qwen3-30B, GSM8K, seed 44. Axes are task performance and negative cost (USD per 1M calls), so upper right is better. Development: gray points are all explored prompts and red points the training (development) Pareto front (24 and 31 prompts, of which 20 and 27 lie within $\epsilon=0.05$ of another front prompt). For D-MO-GEPA (A), green points are the 12 archive members used for parent selection and red crosses the 24 Pareto-optimal prompts that the distance threshold kept out of the archive. Test: red points remain non-dominated (17 of 24, 20 of 31, and 11 of 12) and gray points become dominated. 
    }
\label{fig:diversity_fronts}
\end{figure*}
\subsection{Analysis: Test-Pareto Survival and Diversity of \mogepa{} Fronts}
To better understand whether the training Pareto fronts generalize to test-time trade-offs, we add a test-Pareto survival diagnostic in Table~\ref{tab:mogepa_front_diagnostics}. We call a prompt test-Pareto if, after all prompts of its training front are re-evaluated on the test set, no other prompt of that front dominates it; the check compares a prompt only with its own front, not with other methods. For each front, the table gives the number of prompts, how many are test-Pareto (Test-Pareto Survivors), and whether the Table~\ref{tab:mogepa_table2} pick is one of them. 
This complements Table~\ref{tab:mogepa_table1} by showing whether high-hypervolume fronts correspond to actual non-dominated test trade-offs, rather than only favorable training-front geometry, and complements Table~\ref{tab:mogepa_table2} by checking whether the prompt that Table~\ref{tab:mogepa_table2} selects remains non-dominated once accuracy and cost are measured on the test set.

Among the three \mogepa{} fronts, D-MO-GEPA (A) has the smallest or tied-smallest train front in five of the six settings, and its selected Table~\ref{tab:mogepa_table2} prompt is test-Pareto most often: its survival rate is the highest or tied-highest in five settings, including 1.00 on GSM8K for both models. Converting each rate to seeds (0.33 is one of three) and summing over the six settings, the selected prompt is test-Pareto in 12 of the 18 runs for D-MO-GEPA (A), 9 for D-MO-GEPA (P), and 7 for P-MO-GEPA. This suggests that the diversity-aware archive not only reduces the number of candidates but also provides a more compact set from which the training-selected prompt more frequently remains non-dominated on test data. However, part of this advantage may result from the smaller front, which reduces the number of alternative prompts that could dominate the selected prompt.
Still, in the two settings where P-MO-GEPA's front is no larger than the archive's (Qwen3-30B Subj and AG News), the archive's selected prompt still survives in more seeds (2 versus 1, and 1 versus 0).

For the \mogepa{} fronts,  even an oracle that knows the test set and restricts the pick to test-Pareto survivors gains at most $+0.008$ ($\Delta$Acc in Table~\ref{tab:mogepa_front_diagnostics})
, so the training-accuracy rule of Table~\ref{tab:mogepa_table2} loses little.
Thus, Table~\ref{tab:mogepa_front_diagnostics} supports the conclusion of Tables~\ref{tab:mogepa_table1} and~\ref{tab:mogepa_table2} that \mogepa{} discovers useful accuracy--cost trade-offs, and the archive's selected prompt more often stays non-dominated within its own front on the test set, although part of this advantage may come from the archive's smaller fronts.

\paragraph{Diversity of the reported fronts.} Figure~\ref{fig:diversity_fronts} illustrates the effect of the archive on one setting and seed (one run per method). Without distance filtering, many front prompts of P-MO-GEPA and Naive-MO-GEPA have nearly the same accuracy and cost: 27 of P-MO-GEPA's 31 front prompts and 20 of Naive-MO-GEPA's 24 lie within $\epsilon=0.05$ of another front prompt, so P-MO-GEPA's uniform parent sampling mostly draws prompts that have a near-identical neighbor. The D-MO-GEPA archive keeps 12 prompts spread over training accuracies from 0.23 to 0.95. 
The pattern holds over all 18 runs of each method: with both objectives scaled to each front's own range at the end of the run, 5.5\% of the archive's prompts have another prompt of the same front within $\epsilon$ (not zero, since archive members are not re-checked as the front widens), against 52.3\% for Naive-MO-GEPA, 59.2\% for P-MO-GEPA, and 61.3\% for D-MO-GEPA (P). Despite having fewer prompts, the archive keeps on average 99.2\% (at least 96.1\%) of the training-set hypervolume of the full candidate-pool front of its run (details are provided in the supplementary material).

\section{Threats to validity} \label{sec:threat}
The empirical evaluation has several limitations. First, three seeds are too few for reliable significance tests, so we report mean $\pm$ standard deviation; per-seed values, and same-seed win counts are given in supplementary material. 
Second, the P-vs-D variants comparison isolates the archive given Pareto-aware search, but no configuration separates non-dominated acceptance from Pareto-front parent selection. Third, the normalization bounds of Table~\ref{tab:mogepa_table1} depend on the methods it reports, but the main comparison also holds with MO-CAPO's published bounds. Finally, we use one value of $\epsilon$, the same model for reflection and evaluation, three tasks, and two objectives.

\section{Conclusion} \label{sec:conclusion}

We introduced \mogepa{}, a Pareto-aware extension of GEPA for multi-objective prompt optimization that accepts children and selects parents by Pareto dominance and, in its diversity-aware variant, selects parents from a distance-filtered archive. Across two open-weight models and three tasks, \mogepa{} finds better accuracy--cost fronts than the multi-objective prompt optimizers MO-CAPO and NSGA-II-PO in five of six settings, and when each front is reduced to its prompt with the highest training accuracy, it comes close to the accuracy of single-objective GEPA at a fraction of its inference cost. Against the scalarized Naive-MO-GEPA baseline, front quality is comparable, and the Pareto-based variant returns cheaper selected prompts. The diversity archive returns smaller fronts than the full candidate pool of the same run at nearly the same front quality, and its selected prompt more often stays non-dominated on test data than those of the full pool and the Pareto-based variant, while the full pool exposes more trade-offs to choose from. Future work will investigate additional objectives, such as safety and latency, and preference-aware mechanisms for selecting deployment prompts from the resulting Pareto fronts.




\bibliography{references}






\section*{Supplementary material}

# Supplementary Material

This supplement accompanies the paper. Its tables and figures are numbered S1, S2, …; Tables 1 to 3 and Figure 1 refer to the paper. All results use the runs, models, seeds (42, 43, 44), data splits, and 7.5M-token budget described in the paper.

## Reflection prompts

Table S1 lists the reflection prompts of our runs. Our single-objective GEPA runs use the MO-GEPA template restricted to accuracy, so that their reflection step is comparable to that of MO-GEPA (Experimental Setup of the paper).

Table S1: Reflection prompts used in our runs. MO-GEPA (all variants, including Naive-MO-GEPA) and our single-objective GEPA runs (Single obj GEPA) use the same template and differ only in the bold text: the stated objective, the request for concise instructions, and the score fields of each example record. Both prompts are sent as the user message after the same system message. Angle brackets mark values filled in at run time: the instruction being mutated, and one record per reflection-minibatch example (three with our minibatch size; the implementation keeps at most eight), each with the task input, the raw model output, the parsed answer, the feedback string, the example's scores, and the instruction being mutated. Records are rendered as a Python list, ordered from lowest to highest accuracy; for MO-GEPA, more expensive examples come first among equal accuracy. The mutation-notes field is always None in our runs.

| **MO-GEPA** (P-MO-GEPA, D-MO-GEPA, Naive-MO-GEPA) | **Single-objective GEPA** (Single obj GEPA) |
| --- | --- |
| *System message:*<br>You are a helpful assistant. | *System message:*<br>You are a helpful assistant. |
| *User message:*<br>Improve the instruction for the task while preserving the required output format. **The optimized objectives are task performance and lower inference cost. Prefer clear, concise instructions that still avoid the observed mistakes.** | *User message:*<br>Improve the instruction for the task while preserving the required output format. **The optimization objective is task performance. Prefer clear instructions that avoid the observed mistakes.** |
| Current instruction:<br>⟨*current instruction*⟩ | Current instruction:<br>⟨*current instruction*⟩ |
| Prior useful mutation notes:<br>None | Prior useful mutation notes:<br>None |
| Recent examples with feedback:<br>[{'Inputs': {'input': '⟨*task input*⟩'}, 'Generated Outputs': {'raw': '⟨*model output*⟩', 'extracted_answer': '⟨*parsed answer*⟩'}, 'Feedback': 'Expected ⟨*target*⟩; got ⟨*parsed answer*⟩.', 'Scores': {'performance': ⟨*0.0 or 1.0*⟩, '**cost**': ⟨*example cost*⟩, '**scalar_score**': ⟨*scalar score*⟩}, 'Current Prompt': '⟨*current instruction*⟩'}, ...] | Recent examples with feedback:<br>[{'Inputs': {'input': '⟨*task input*⟩'}, 'Generated Outputs': {'raw': '⟨*model output*⟩', 'extracted_answer': '⟨*parsed answer*⟩'}, 'Feedback': 'Expected ⟨*target*⟩; got ⟨*parsed answer*⟩.', 'Scores': {'performance': ⟨*0.0 or 1.0*⟩}, 'Current Prompt': '⟨*current instruction*⟩'}, ...] |
| Return only the revised instruction text. Do not add markdown fences. | Return only the revised instruction text. Do not add markdown fences. |

## Front quality: normalization bounds and per-seed values

Table S2 repeats Table 1 of the paper with MO-CAPO's published normalization bounds instead of bounds built from the methods in Table 1. Under these bounds, the best MO-GEPA variant again has a lower nR2 and a higher $HV_{opt}$ and $HV_{pes}$ than both MO-CAPO and NSGA-II-PO in five of the six settings, all except Qwen3-30B AG News. Table S3 gives the per-seed values behind Table 1.

Table S2: Sensitivity of Table 1 of the paper to the normalization bounds. Same runs, metrics, reference point $r = (1.1, 1.1)$, and three seeds (42, 43, 44; mean ± standard deviation) as Table 1, but every nR2 and HV value here is normalized with MO-CAPO's published per model-dataset bounds, which were derived without our runs, instead of the bounds used in Table 1. Prompts that are cheaper or more accurate than every MO-CAPO incumbent fall outside $[0, 1]$ under these bounds, so nR2 can be negative and HV can exceed 1.21. nR2 ↓; $HV_{opt}$/$HV_{pes}$ ↑; Gap ↓. Naive-MO-GEPA is the scalarized GEPA baseline. Bold indicates the best value per model-dataset combination at the printed precision, including Initial Prompts; tied values are all bold.

| **Model** | **Optimizer** | **GSM8K** | | | | **Subj** | | | | **AG News** | | | |
|---|---|---|---|---|---|---|---|---|---|---|---|---|---|
| | | nR2 ↓ | $HV_{opt}$ ↑ | $HV_{pes}$ ↑ | Gap ↓ | nR2 ↓ | $HV_{opt}$ ↑ | $HV_{pes}$ ↑ | Gap ↓ | nR2 ↓ | $HV_{opt}$ ↑ | $HV_{pes}$ ↑ | Gap ↓ |
| Mistral-3.2-24B | Initial Prompts | $0.387_{\pm.013}$ | $0.352_{\pm.029}$ | $0.352_{\pm.029}$ | $\mathbf{0.000}_{\pm.000}$ | $0.383_{\pm.071}$ | $0.361_{\pm.153}$ | $0.361_{\pm.153}$ | $\mathbf{0.000}_{\pm.001}$ | $0.177_{\pm.047}$ | $0.806_{\pm.105}$ | $0.806_{\pm.105}$ | $\mathbf{0.000}_{\pm.000}$ |
| | NSGA-II-PO | $0.122_{\pm.038}$ | $0.920_{\pm.086}$ | $0.896_{\pm.096}$ | $0.024_{\pm.023}$ | $0.130_{\pm.024}$ | $0.880_{\pm.077}$ | $0.842_{\pm.085}$ | $0.038_{\pm.054}$ | $0.224_{\pm.066}$ | $0.713_{\pm.137}$ | $0.649_{\pm.168}$ | $0.064_{\pm.063}$ |
| | MO-CAPO | $0.110_{\pm.034}$ | $0.943_{\pm.080}$ | $0.930_{\pm.073}$ | $0.013_{\pm.015}$ | $0.129_{\pm.026}$ | $0.898_{\pm.093}$ | $0.884_{\pm.109}$ | $0.014_{\pm.016}$ | $0.231_{\pm.031}$ | $0.704_{\pm.099}$ | $0.457_{\pm.360}$ | $0.247_{\pm.393}$ |
| | Naive-MO-GEPA | $-0.056_{\pm.005}$ | $2.068_{\pm.109}$ | $1.991_{\pm.134}$ | $0.078_{\pm.100}$ | $\mathbf{0.083}_{\pm.017}$ | $\mathbf{1.054}_{\pm.037}$ | $\mathbf{1.027}_{\pm.019}$ | $0.027_{\pm.021}$ | $\mathbf{0.096}_{\pm.017}$ | $\mathbf{1.179}_{\pm.118}$ | $0.929_{\pm.012}$ | $0.250_{\pm.127}$ |
| | P-MO-GEPA | $-0.062_{\pm.002}$ | $2.095_{\pm.110}$ | $2.065_{\pm.092}$ | $0.030_{\pm.030}$ | $0.087_{\pm.026}$ | $1.017_{\pm.077}$ | $0.994_{\pm.068}$ | $0.023_{\pm.028}$ | $0.125_{\pm.024}$ | $1.047_{\pm.067}$ | $\mathbf{0.992}_{\pm.101}$ | $0.055_{\pm.034}$ |
| | D-MO-GEPA (A) | $\mathbf{-0.063}_{\pm.006}$ | $2.100_{\pm.021}$ | $\mathbf{2.067}_{\pm.074}$ | $0.033_{\pm.055}$ | $0.099_{\pm.016}$ | $0.984_{\pm.049}$ | $0.976_{\pm.062}$ | $0.008_{\pm.013}$ | $0.106_{\pm.067}$ | $1.062_{\pm.153}$ | $0.980_{\pm.094}$ | $0.082_{\pm.101}$ |
| | D-MO-GEPA (P) | $-0.061_{\pm.008}$ | $\mathbf{2.108}_{\pm.026}$ | $2.057_{\pm.069}$ | $0.051_{\pm.042}$ | $0.102_{\pm.014}$ | $0.984_{\pm.049}$ | $0.961_{\pm.060}$ | $0.024_{\pm.024}$ | $0.106_{\pm.067}$ | $1.062_{\pm.153}$ | $0.980_{\pm.094}$ | $0.082_{\pm.101}$ |
| Qwen3-30B | Initial Prompts | $0.374_{\pm.011}$ | $0.361_{\pm.018}$ | $0.361_{\pm.018}$ | $\mathbf{0.000}_{\pm.000}$ | $0.264_{\pm.061}$ | $0.590_{\pm.126}$ | $0.590_{\pm.126}$ | $\mathbf{0.000}_{\pm.000}$ | $0.269_{\pm.020}$ | $0.628_{\pm.040}$ | $0.613_{\pm.046}$ | $\mathbf{0.014}_{\pm.012}$ |
| | NSGA-II-PO | $0.343_{\pm.006}$ | $0.399_{\pm.009}$ | $0.399_{\pm.009}$ | $\mathbf{0.000}_{\pm.000}$ | $0.111_{\pm.023}$ | $0.927_{\pm.061}$ | $0.913_{\pm.079}$ | $0.014_{\pm.020}$ | $\mathbf{0.177}_{\pm.021}$ | $\mathbf{0.826}_{\pm.063}$ | $\mathbf{0.782}_{\pm.029}$ | $0.044_{\pm.042}$ |
| | MO-CAPO | $0.340_{\pm.006}$ | $0.410_{\pm.018}$ | $0.406_{\pm.021}$ | $0.004_{\pm.004}$ | $0.106_{\pm.005}$ | $0.930_{\pm.015}$ | $0.925_{\pm.022}$ | $0.005_{\pm.006}$ | $0.190_{\pm.027}$ | $0.808_{\pm.067}$ | $0.704_{\pm.082}$ | $0.104_{\pm.134}$ |
| | Naive-MO-GEPA | $0.100_{\pm.016}$ | $1.200_{\pm.020}$ | $1.196_{\pm.020}$ | $0.004_{\pm.002}$ | $\mathbf{0.072}_{\pm.010}$ | $\mathbf{1.050}_{\pm.035}$ | $\mathbf{1.044}_{\pm.038}$ | $0.007_{\pm.005}$ | $0.203_{\pm.031}$ | $0.792_{\pm.062}$ | $0.770_{\pm.072}$ | $0.022_{\pm.017}$ |
| | P-MO-GEPA | $0.134_{\pm.064}$ | $\mathbf{1.208}_{\pm.022}$ | $1.193_{\pm.012}$ | $0.015_{\pm.015}$ | $0.099_{\pm.090}$ | $0.969_{\pm.227}$ | $0.969_{\pm.227}$ | $\mathbf{0.000}_{\pm.000}$ | $0.220_{\pm.042}$ | $0.756_{\pm.049}$ | $0.721_{\pm.088}$ | $0.035_{\pm.044}$ |
| | D-MO-GEPA (A) | $\mathbf{0.096}_{\pm.015}$ | $1.191_{\pm.031}$ | $1.182_{\pm.045}$ | $0.008_{\pm.014}$ | $0.073_{\pm.017}$ | $1.037_{\pm.053}$ | $1.034_{\pm.059}$ | $0.004_{\pm.006}$ | $0.207_{\pm.028}$ | $0.793_{\pm.067}$ | $0.742_{\pm.055}$ | $0.051_{\pm.041}$ |
| | D-MO-GEPA (P) | $0.101_{\pm.016}$ | $1.204_{\pm.021}$ | $\mathbf{1.201}_{\pm.024}$ | $0.003_{\pm.003}$ | $0.074_{\pm.014}$ | $1.041_{\pm.047}$ | $1.034_{\pm.045}$ | $0.008_{\pm.008}$ | $0.207_{\pm.028}$ | $0.793_{\pm.067}$ | $0.742_{\pm.054}$ | $0.051_{\pm.041}$ |

Table S3: Per-seed values behind Table 1 of the paper: nR2, $HV_{opt}$, $HV_{pes}$, and Gap for each seed separately (no averaging over seeds), computed with the same normalization bounds and reference point $r = (1.1, 1.1)$ as Table 1, not with MO-CAPO's published bounds. Normalization bounds come only from the methods in this table: MO-CAPO's incumbent rule applied to their Initial Prompts, NSGA-II-PO, and MO-CAPO runs, widened with the reported fronts of our runs. For a given seed, every method uses the same development and test split and the same draw of initial instructions. nR2 ↓; $HV_{opt}$/$HV_{pes}$ ↑; Gap ↓. Naive-MO-GEPA is the scalarized GEPA baseline. Bold indicates the best value per model, dataset, and seed at the printed precision, including Initial Prompts; tied values are all bold.

| **Model** | **Optimizer** | **Seed** | **GSM8K** | | | | **Subj** | | | | **AG News** | | | |
|---|---|---|---|---|---|---|---|---|---|---|---|---|---|---|
| | | | nR2 ↓ | $HV_{opt}$ ↑ | $HV_{pes}$ ↑ | Gap ↓ | nR2 ↓ | $HV_{opt}$ ↑ | $HV_{pes}$ ↑ | Gap ↓ | nR2 ↓ | $HV_{opt}$ ↑ | $HV_{pes}$ ↑ | Gap ↓ |
| Mistral-3.2-24B | Initial Prompts | 42 | 0.430 | 0.272 | 0.272 | **0.000** | 0.154 | 0.849 | 0.849 | **0.000** | 0.229 | 0.647 | 0.647 | **0.000** |
| | | 43 | 0.416 | 0.294 | 0.294 | **0.000** | 0.168 | 0.819 | 0.819 | **0.000** | 0.315 | 0.474 | 0.474 | **0.000** |
| | | 44 | 0.418 | 0.291 | 0.291 | **0.000** | 0.117 | 0.928 | 0.928 | **0.000** | 0.279 | 0.538 | 0.538 | **0.000** |
| | NSGA-II-PO | 42 | 0.285 | 0.518 | 0.501 | 0.016 | 0.089 | 1.028 | 1.026 | 0.002 | 0.264 | 0.573 | 0.572 | **0.000** |
| | | 43 | 0.311 | 0.469 | 0.459 | 0.010 | 0.070 | 1.085 | 1.082 | 0.003 | 0.392 | 0.359 | 0.311 | 0.047 |
| | | 44 | 0.276 | 0.533 | 0.533 | **0.000** | 0.076 | 1.064 | 1.027 | 0.037 | 0.309 | 0.509 | 0.419 | 0.089 |
| | MO-CAPO | 42 | 0.279 | 0.534 | 0.523 | 0.011 | 0.091 | 1.027 | 1.015 | 0.012 | 0.297 | 0.525 | 0.500 | 0.025 |
| | | 43 | 0.304 | 0.480 | 0.479 | 0.002 | 0.074 | 1.090 | 1.090 | **0.000** | 0.327 | 0.391 | 0.388 | 0.002 |
| | | 44 | 0.278 | 0.532 | 0.529 | 0.003 | 0.078 | 1.080 | 1.076 | 0.003 | 0.366 | 0.511 | 0.035 | 0.476 |
| | Naive-MO-GEPA | 42 | 0.077 | 1.040 | 0.967 | 0.073 | **0.048** | **1.130** | **1.129** | 0.002 | 0.201 | **0.935** | 0.649 | 0.286 |
| | | 43 | 0.108 | 0.948 | 0.939 | 0.009 | 0.046 | 1.130 | 1.118 | 0.012 | **0.206** | **0.757** | **0.662** | 0.095 |
| | | 44 | 0.074 | 1.065 | **1.059** | 0.006 | **0.037** | **1.155** | **1.138** | 0.017 | 0.214 | **0.864** | 0.638 | 0.225 |
| | P-MO-GEPA | 42 | **0.073** | **1.054** | **1.049** | 0.005 | 0.058 | 1.071 | 1.067 | 0.005 | 0.198 | 0.757 | 0.716 | 0.042 |
| | | 43 | 0.107 | 0.955 | 0.950 | 0.005 | **0.039** | **1.136** | **1.130** | 0.005 | 0.244 | 0.686 | 0.610 | 0.076 |
| | | 44 | **0.069** | **1.077** | 1.053 | 0.024 | 0.042 | 1.142 | 1.068 | 0.074 | **0.172** | 0.795 | **0.779** | 0.016 |
| | D-MO-GEPA (A) | 42 | 0.090 | 1.005 | 0.968 | 0.037 | 0.059 | 1.063 | 1.031 | 0.032 | **0.172** | 0.800 | **0.773** | 0.027 |
| | | 43 | **0.073** | 1.042 | **1.042** | **0.000** | 0.045 | 1.108 | 1.107 | **0.000** | 0.251 | 0.617 | 0.610 | 0.008 |
| | | 44 | 0.074 | 1.053 | 1.053 | 0.001 | 0.040 | 1.128 | 1.128 | **0.000** | 0.200 | 0.861 | 0.696 | 0.165 |
| | D-MO-GEPA (P) | 42 | 0.090 | 1.005 | 0.968 | 0.037 | 0.059 | 1.064 | 1.031 | 0.033 | **0.172** | 0.800 | **0.773** | 0.027 |
| | | 43 | **0.073** | **1.048** | 1.029 | 0.018 | 0.047 | 1.108 | 1.090 | 0.018 | 0.251 | 0.617 | 0.610 | 0.008 |
| | | 44 | 0.076 | 1.057 | 1.051 | 0.005 | 0.040 | 1.128 | 1.128 | **0.000** | 0.200 | 0.861 | 0.696 | 0.165 |
| Qwen3-30B | Initial Prompts | 42 | 0.423 | 0.287 | 0.287 | **0.000** | 0.338 | 0.455 | 0.455 | **0.000** | 0.258 | 0.617 | 0.617 | **0.000** |
| | | 43 | 0.427 | 0.282 | 0.282 | **0.000** | 0.311 | 0.512 | 0.512 | **0.000** | 0.295 | 0.558 | 0.537 | 0.021 |
| | | 44 | 0.405 | 0.314 | 0.314 | **0.000** | 0.210 | 0.727 | 0.727 | **0.000** | 0.262 | 0.631 | 0.611 | 0.021 |
| | NSGA-II-PO | 42 | 0.376 | 0.343 | 0.343 | **0.000** | 0.141 | 0.874 | 0.832 | 0.042 | **0.186** | **0.764** | **0.755** | 0.009 |
| | | 43 | 0.371 | 0.331 | 0.331 | **0.000** | 0.099 | 0.959 | 0.955 | 0.003 | **0.201** | **0.748** | 0.717 | 0.031 |
| | | 44 | 0.388 | 0.325 | 0.325 | **0.000** | 0.080 | 1.011 | 1.009 | 0.002 | **0.160** | **0.860** | 0.770 | 0.090 |
| | MO-CAPO | 42 | 0.368 | 0.366 | 0.366 | **0.000** | 0.110 | 0.933 | 0.919 | 0.014 | 0.188 | 0.763 | 0.754 | 0.009 |
| | | 43 | 0.372 | 0.333 | 0.325 | 0.008 | 0.095 | 0.968 | 0.968 | **0.000** | 0.224 | 0.714 | 0.670 | 0.044 |
| | | 44 | 0.387 | 0.334 | 0.331 | 0.003 | 0.100 | 0.952 | 0.949 | 0.003 | 0.172 | 0.842 | 0.584 | 0.258 |
| | Naive-MO-GEPA | 42 | 0.083 | 1.053 | 1.050 | 0.003 | 0.070 | 1.046 | 1.037 | 0.009 | 0.230 | 0.714 | 0.675 | 0.040 |
| | | 43 | 0.088 | 1.081 | 1.076 | 0.005 | 0.047 | 1.124 | 1.123 | 0.002 | 0.213 | 0.738 | 0.730 | 0.009 |
| | | 44 | 0.064 | 1.092 | 1.090 | 0.002 | 0.056 | 1.094 | 1.082 | 0.012 | 0.170 | 0.829 | **0.813** | 0.016 |
| | P-MO-GEPA | 42 | **0.071** | **1.073** | **1.073** | 0.001 | 0.216 | 0.701 | 0.701 | **0.000** | 0.217 | 0.704 | 0.685 | 0.019 |
| | | 43 | 0.100 | 1.069 | 1.056 | 0.013 | **0.031** | **1.150** | **1.149** | 0.001 | 0.265 | 0.693 | 0.612 | 0.081 |
| | | 44 | 0.062 | **1.109** | 1.078 | 0.031 | **0.028** | **1.139** | **1.138** | 0.001 | 0.184 | 0.779 | 0.779 | **0.000** |
| | D-MO-GEPA (A) | 42 | 0.080 | 1.033 | 1.009 | 0.025 | **0.040** | 1.116 | **1.116** | **0.000** | 0.238 | 0.705 | 0.651 | 0.054 |
| | | 43 | **0.080** | 1.075 | 1.075 | **0.000** | 0.089 | 1.003 | 0.990 | 0.013 | 0.204 | 0.747 | **0.739** | **0.008** |
| | | 44 | **0.059** | 1.092 | 1.092 | **0.000** | 0.055 | 1.102 | 1.102 | **0.000** | 0.182 | 0.833 | 0.744 | 0.089 |
| | D-MO-GEPA (P) | 42 | 0.079 | 1.057 | 1.051 | 0.006 | 0.046 | **1.117** | 1.098 | 0.019 | 0.238 | 0.705 | 0.651 | 0.053 |
| | | 43 | **0.080** | **1.084** | **1.083** | 0.002 | 0.089 | 1.015 | 1.009 | 0.007 | 0.204 | 0.747 | **0.739** | **0.008** |
| | | 44 | **0.059** | 1.098 | **1.097** | 0.001 | 0.055 | 1.103 | 1.102 | **0.000** | 0.182 | 0.833 | 0.744 | 0.089 |

# Selected prompts: per-seed values

Table S4 gives the per-seed test accuracy and cost behind Table 2 of the paper.

Table S4: Per-seed values behind Table 2 of the paper: held-out test accuracy and cost of the selected prompt for each seed separately (no averaging over seeds), with the same selection rule as Table 2. Accuracy and cost are raw test-set values, so no normalization bounds are involved. Cost is the selected prompt's average test-set cost in USD per 1M task calls. For a given seed, every method uses the same development and test split and the same draw of initial instructions. Single obj GEPA rows are our own runs with the MO-GEPA reflection prompt restricted to accuracy (Table S1); Initial Prompts, CAPO, EvoPromptGA, NSGA-II-PO, and MO-CAPO are MO-CAPO's released runs. Naive-MO-GEPA is the scalarized GEPA baseline. Bold indicates the best accuracy and lowest cost per model, dataset, and seed at the printed precision, including Initial Prompts; tied values are all bold.

| | | | **GSM8K** | | **Subj** | | **AG News** | |
|---|---|---|---|---|---|---|---|---|
| **Model** | **Optimizer** | **Seed** | Acc ↑ | Cost ↓ | Acc ↑ | Cost ↓ | Acc ↑ | Cost ↓ |
| Mistral-3.2-24B | Initial Prompts | 42 | 0.448 | 80.05 | 0.658 | **9.19** | 0.870 | **10.88** |
| | | 43 | 0.472 | 79.83 | 0.630 | **8.33** | 0.848 | **10.83** |
| | | 44 | 0.468 | 79.88 | 0.730 | **7.99** | 0.860 | 14.53 |
| | CAPO | 42 | 0.734 | 108.67 | **0.904** | 23.44 | 0.854 | 14.48 |
| | | 43 | 0.774 | 109.68 | **0.950** | 18.72 | 0.818 | 18.81 |
| | | 44 | 0.748 | 87.01 | **0.942** | 27.02 | 0.860 | 24.33 |
| | Single obj GEPA | 42 | **0.960** | 152.51 | 0.856 | 93.54 | 0.852 | 46.30 |
| | | 43 | 0.938 | 136.67 | 0.926 | 121.35 | 0.860 | 73.25 |
| | | 44 | 0.952 | 142.98 | 0.938 | 55.04 | **0.896** | 56.82 |
| | EvoPromptGA | 42 | 0.440 | 80.41 | 0.770 | 9.30 | 0.874 | 10.94 |
| | | 43 | 0.470 | 78.98 | 0.780 | 10.41 | 0.850 | **10.83** |
| | | 44 | 0.408 | 82.27 | 0.786 | 9.49 | 0.844 | 12.86 |
| | NSGA-II-PO | 42 | 0.764 | 103.25 | 0.888 | 20.07 | 0.862 | 11.87 |
| | | 43 | 0.692 | 138.57 | 0.916 | 19.15 | 0.834 | 14.06 |
| | | 44 | 0.774 | 92.45 | 0.908 | 18.76 | 0.852 | 14.65 |
| | MO-CAPO | 42 | 0.772 | 99.81 | 0.880 | 17.80 | 0.856 | 13.35 |
| | | 43 | 0.710 | 96.39 | 0.944 | 20.34 | 0.858 | 23.76 |
| | | 44 | 0.772 | 94.21 | 0.934 | 20.23 | 0.830 | 30.74 |
| | Naive-MO-GEPA | 42 | 0.936 | **49.88** | 0.892 | 11.67 | 0.870 | 12.34 |
| | | 43 | 0.924 | 44.72 | 0.918 | 11.00 | **0.878** | 17.67 |
| | | 44 | **0.954** | 79.96 | 0.890 | 9.06 | 0.866 | 14.25 |
| | P-MO-GEPA | 42 | 0.942 | 53.87 | 0.872 | 9.62 | 0.878 | 12.28 |
| | | 43 | **0.942** | 50.90 | 0.912 | 10.05 | 0.864 | 13.37 |
| | | 44 | 0.936 | **54.80** | 0.904 | 10.41 | 0.884 | 11.56 |
| | D-MO-GEPA (A) | 42 | 0.952 | 54.92 | 0.872 | 9.91 | **0.888** | 12.26 |
| | | 43 | **0.942** | **38.46** | 0.888 | 9.47 | 0.864 | 12.21 |
| | | 44 | 0.948 | 93.71 | 0.890 | 9.95 | 0.872 | **11.14** |
| | D-MO-GEPA (P) | 42 | 0.952 | 54.92 | 0.872 | 9.91 | **0.888** | 12.26 |
| | | 43 | 0.940 | 45.77 | 0.880 | 9.45 | 0.864 | 12.21 |
| | | 44 | 0.948 | 93.71 | 0.890 | 9.95 | 0.872 | **11.14** |
| Qwen3-30B | Initial Prompts | 42 | 0.534 | 101.40 | 0.720 | **10.52** | 0.856 | 16.14 |
| | | 43 | 0.522 | 101.04 | 0.738 | **10.52** | 0.840 | 16.25 |
| | | 44 | 0.564 | 99.22 | 0.804 | 11.25 | 0.854 | 14.15 |
| | CAPO | 42 | 0.674 | 124.21 | **0.922** | 32.75 | **0.896** | 55.37 |
| | | 43 | 0.684 | 174.25 | 0.872 | 31.36 | **0.888** | 37.10 |
| | | 44 | 0.636 | 120.65 | **0.934** | 48.18 | **0.916** | 34.80 |
| | Single obj GEPA | 42 | **0.962** | 122.84 | 0.898 | 95.86 | 0.886 | 35.53 |
| | | 43 | **0.966** | 187.73 | 0.898 | 49.05 | 0.870 | 76.92 |
| | | 44 | **0.952** | 166.47 | 0.924 | 79.94 | 0.896 | 29.28 |
| | EvoPromptGA | 42 | 0.536 | 101.62 | 0.782 | 11.31 | 0.858 | 15.93 |
| | | 43 | 0.528 | 100.81 | 0.764 | 11.93 | 0.832 | 14.98 |
| | | 44 | 0.548 | 98.89 | 0.802 | 11.25 | 0.890 | 14.62 |
| | NSGA-II-PO | 42 | 0.670 | 124.17 | 0.852 | 21.80 | 0.890 | 20.03 |
| | | 43 | 0.682 | 174.23 | 0.892 | 26.29 | 0.884 | 32.35 |
| | | 44 | 0.620 | 121.21 | 0.910 | 23.21 | 0.904 | 40.72 |
| | MO-CAPO | 42 | 0.680 | 122.99 | 0.876 | 20.90 | 0.888 | 26.74 |
| | | 43 | 0.686 | 174.11 | 0.890 | 26.63 | 0.874 | 22.36 |
| | | 44 | 0.620 | 121.15 | 0.888 | 21.47 | 0.892 | 70.69 |
| | Naive-MO-GEPA | 42 | 0.930 | 61.50 | 0.906 | 17.97 | 0.868 | 16.28 |
| | | 43 | 0.944 | **66.60** | 0.920 | 14.23 | 0.876 | 26.43 |
| | | 44 | 0.946 | 64.50 | 0.924 | 24.08 | 0.894 | 17.68 |
| | P-MO-GEPA | 42 | 0.930 | 53.77 | 0.802 | 14.31 | 0.874 | **14.85** |
| | | 43 | 0.934 | 66.88 | **0.926** | 11.99 | 0.852 | **13.57** |
| | | 44 | 0.928 | **56.19** | 0.924 | **9.75** | 0.888 | **13.21** |
| | D-MO-GEPA (A) | 42 | 0.912 | **48.14** | **0.922** | 14.18 | 0.864 | 19.24 |
| | | 43 | 0.940 | 67.14 | 0.884 | 13.51 | 0.880 | 19.15 |
| | | 44 | 0.940 | 65.07 | 0.930 | 21.77 | 0.888 | 21.97 |
| | D-MO-GEPA (P) | 42 | 0.928 | 52.37 | 0.916 | 14.29 | 0.864 | 19.24 |
| | | 43 | 0.940 | 67.14 | 0.884 | 13.51 | 0.880 | 19.15 |
| | | 44 | 0.940 | 65.07 | 0.930 | 21.77 | 0.888 | 21.97 |

# Same-seed comparisons

Table S5 compares methods run by run, using the per-seed values of Tables S3 and S4. D-MO-GEPA (A) has a lower nR2 than MO-CAPO in 16 of the 18 runs and a higher $\text{HV}_{pes}$ in 17, and every MO-GEPA front returns a cheaper selected prompt than single-objective GEPA in all 18 runs.

Table S5: Seed-paired comparisons over the 18 runs (two models $\times$ three datasets $\times$ three seeds). Each cell gives the number of runs in which the first method is better/worse than/tied with the second, comparing the per-seed values of Tables S3 and S4 at their printed precision. Better means a lower nR2 or cost, or a higher HV or accuracy; Acc and Cost refer to the selected prompt of Table 2 of the paper.

| Comparison | nR2 | $HV_{opt}$ | $HV_{pes}$ | Acc | Cost |
|---|---|---|---|---|---|
| D-MO-GEPA (A) vs. MO-CAPO | 16/2/0 | 16/2/0 | 17/1/0 | – | – |
| D-MO-GEPA (A) vs. NSGA-II-PO | 15/3/0 | 15/3/0 | 16/2/0 | – | – |
| P-MO-GEPA vs. Naive-MO-GEPA | 11/7/0 | 8/10/0 | 9/9/0 | 7/9/2 | 14/4/0 |
| D-MO-GEPA (A) vs. Naive-MO-GEPA | 10/7/1 | 5/12/1 | 8/10/0 | 7/10/1 | 11/7/0 |
| D-MO-GEPA (P) vs. Naive-MO-GEPA | 9/9/0 | 8/10/0 | 10/8/0 | 7/10/1 | 10/8/0 |
| P-MO-GEPA vs. Single obj GEPA | – | – | – | 5/12/1 | 18/0/0 |
| D-MO-GEPA (A) vs. Single obj GEPA | – | – | – | 7/11/0 | 18/0/0 |
| D-MO-GEPA (P) vs. Single obj GEPA | – | – | – | 7/11/0 | 18/0/0 |

# Naive-MO-GEPA front diagnostics and front diversity

Table S6 gives, for the scalarized Naive-MO-GEPA baseline, the front diagnostics that Table 3 of the paper reports for the MO-GEPA fronts. Summed over the six settings, its selected prompt is test-Pareto in 6 of the 18 runs, against 12 for D-MO-GEPA (A) in Table 3. Table S7 reports, for all runs, the share of near-duplicate prompts in each reported front and the training-set hypervolume that the D-MO-GEPA (A) archive keeps. Pooled over all 18 runs, 5.5% of the archive's prompts have a near-duplicate, against 52.3% to 61.3% for the other fronts, while the archive keeps on average 99.2% (at least 96.1%) of the hypervolume of the full candidate-pool front of the same run. The archive's share is not zero because the archive checks the threshold only when a prompt enters, with the objectives normalized over the candidate-pool front at that time (the Archive update paragraph of the paper), whereas Table S7 normalizes over the final front. Archive members are not checked again, so when the search later finds prompts that widen the front's range, two members that were at least $\epsilon$ apart when the later one entered can end up closer than $\epsilon$ on the final range. This happens for 9 of the 164 archive prompts, all in three runs: Mistral-3.2-24B GSM8K seeds 42 and 44, and Qwen3-30B Subj seed 42. For example, in Mistral-3.2-24B GSM8K seed 44, two archive prompts with accuracy 0.873 and 0.843 and cost 34.9 and 33.6 were 0.293 apart when the second one entered, while the front spanned accuracies from 0.843 to 0.920; on the final range, with accuracies from 0.237 to 0.967, they are 0.031 apart.

Table S6: **Naive-MO-GEPA** front diagnostics at 7.5M token budget. Train-front Size counts prompts in the reported development Pareto front. Test-Pareto Survivors counts how many prompts from that front remain non-dominated under test accuracy and cost. Oracle Pick applies the selection rule of Table 2 of the paper after filtering to test-Pareto survivors: highest development performance, with development cost as a tie-break. This oracle filtering uses test-set information and is a diagnostic upper bound, not a deployable selection rule. Unfiltered Pick Survives counts the seeds, out of three, in which the unfiltered Table 2 pick is already test-Pareto.

| **Model** | **Dataset** | **Optimizer** | Train-front Size | Test-Pareto Survivors $\uparrow$ | Oracle Pick Acc $\uparrow$ | Oracle Pick Cost $\downarrow$ | $\Delta$ Acc (Oracle–Unfiltered) | Unfiltered Pick Survives (of 3) $\uparrow$ |
|---|---|---|---|---|---|---|---|---|
| Mistral-3.2-24B | GSM8K | Naive-MO-GEPA | $13.0_{\pm 6.1}$ | $9.7_{\pm 6.7}$ | $0.943_{\pm .012}$ | $57.71_{\pm 19.58}$ | $+0.005$ | $1/3$ |
| | Subj | Naive-MO-GEPA | $11.0_{\pm 2.6}$ | $8.3_{\pm 2.1}$ | $0.907_{\pm .016}$ | $10.08_{\pm 1.39}$ | $+0.007$ | $1/3$ |
| | AG News | Naive-MO-GEPA | $8.7_{\pm 3.8}$ | $3.7_{\pm 3.8}$ | $0.889_{\pm .003}$ | $10.97_{\pm 3.77}$ | $+0.018$ | $0/3$ |
| Qwen3-30B | GSM8K | Naive-MO-GEPA | $19.0_{\pm 5.0}$ | $15.3_{\pm 3.8}$ | $0.940_{\pm .009}$ | $57.30_{\pm 11.97}$ | $+0.000$ | $2/3$ |
| | Subj | Naive-MO-GEPA | $12.3_{\pm 3.1}$ | $8.3_{\pm 1.2}$ | $0.917_{\pm .008}$ | $18.50_{\pm 5.05}$ | $+0.001$ | $2/3$ |
| | AG News | Naive-MO-GEPA | $8.0_{\pm 3.0}$ | $4.0_{\pm 1.7}$ | $0.881_{\pm .008}$ | $17.78_{\pm 5.41}$ | $+0.002$ | $0/3$ |

Table S7: Front diversity on the training set. Near-duplicate share: percentage of the reported front's prompts whose nearest other prompt of the same front is closer than the archive threshold $\epsilon = 0.05$ under the distance $d$ of the archive rule, with both objectives min-max normalized over that front; pooled over the three seeds. HV kept: training-set hypervolume of the D-MO-GEPA (A) archive as a percentage of that of the full candidate-pool front of the same run (D-MO-GEPA (P)), with objectives normalized over the full front and reference point $(1.1, 1.1)$; mean over seeds, minimum in parentheses.

| | | Near-duplicate share (%) ↓ | | | | HV kept (%) |
|---|---|---|---|---|---|---|
| Model | Dataset | Naive | P | D (P) | D (A) | D (A) vs. D (P) |
| Mistral-3.2-24B | GSM8K | 69.2 | 69.0 | 68.1 | 22.6 | 98.5 (96.1) |
| | Subj | 39.4 | 23.3 | 50.0 | 0.0 | 99.4 (99.0) |
| | AG News | 30.8 | 56.2 | 6.5 | 0.0 | 99.9 (99.8) |
| Qwen3-30B | GSM8K | 75.4 | 85.7 | 91.5 | 0.0 | 98.1 (97.4) |
| | Subj | 43.2 | 18.2 | 58.8 | 7.7 | 99.6 (99.3) |
| | AG News | 25.0 | 31.6 | 10.0 | 0.0 | 100.0 (100.0) |
| All 18 runs | | 52.3 | 59.2 | 61.3 | 5.5 | 99.2 (96.1) |

# Per-run fronts of the multi-objective methods

Figures S1 to S18 show, for every run behind Tables 1 to 3 of the paper, the reported fronts of Naive-MO-GEPA, P-MO-GEPA, and D-MO-GEPA. Each front has a development panel and a test panel. The axes are task performance and negative cost (USD per 1M task calls), so the upper right is better. In development panels, gray points are all explored prompts and red points the development Pareto front; in the D-MO-GEPA (A) development panel, green points are the archive used for parent selection and red crosses mark Pareto-optimal prompts that the distance threshold kept out of the archive. Test panels re-evaluate the reported front on the test set: red points are not dominated by another prompt of the same front, and gray points are. D-MO-GEPA (A) and D-MO-GEPA (P) are the archive and the full candidate-pool front of the same run. Figure 1 of the paper shows one of these runs (Qwen3-30B, GSM8K, seed 44).

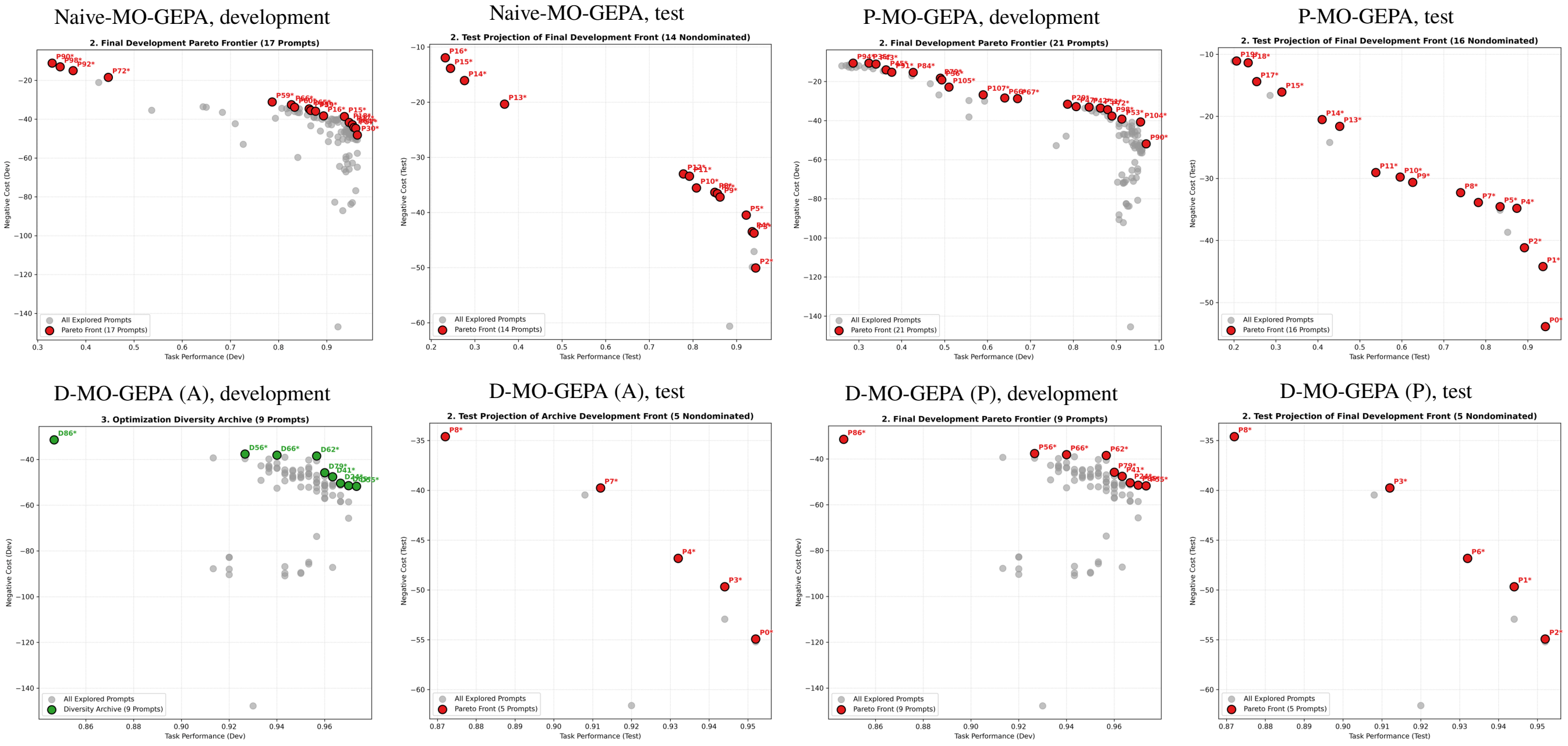


Figure S1: Mistral-3.2-24B, GSM8K, seed 42.

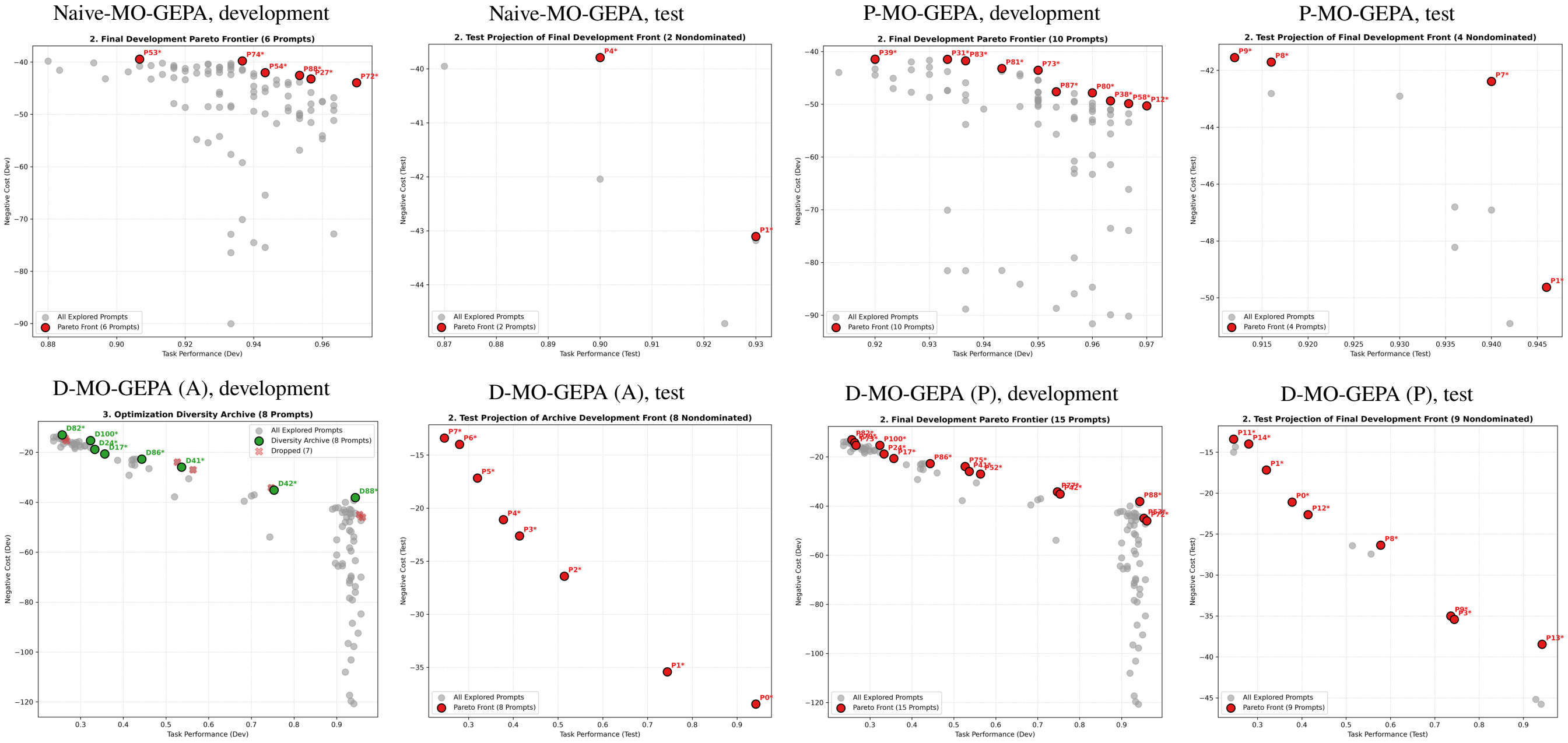


Figure S2: Mistral-3.2-24B, GSM8K, seed 43.

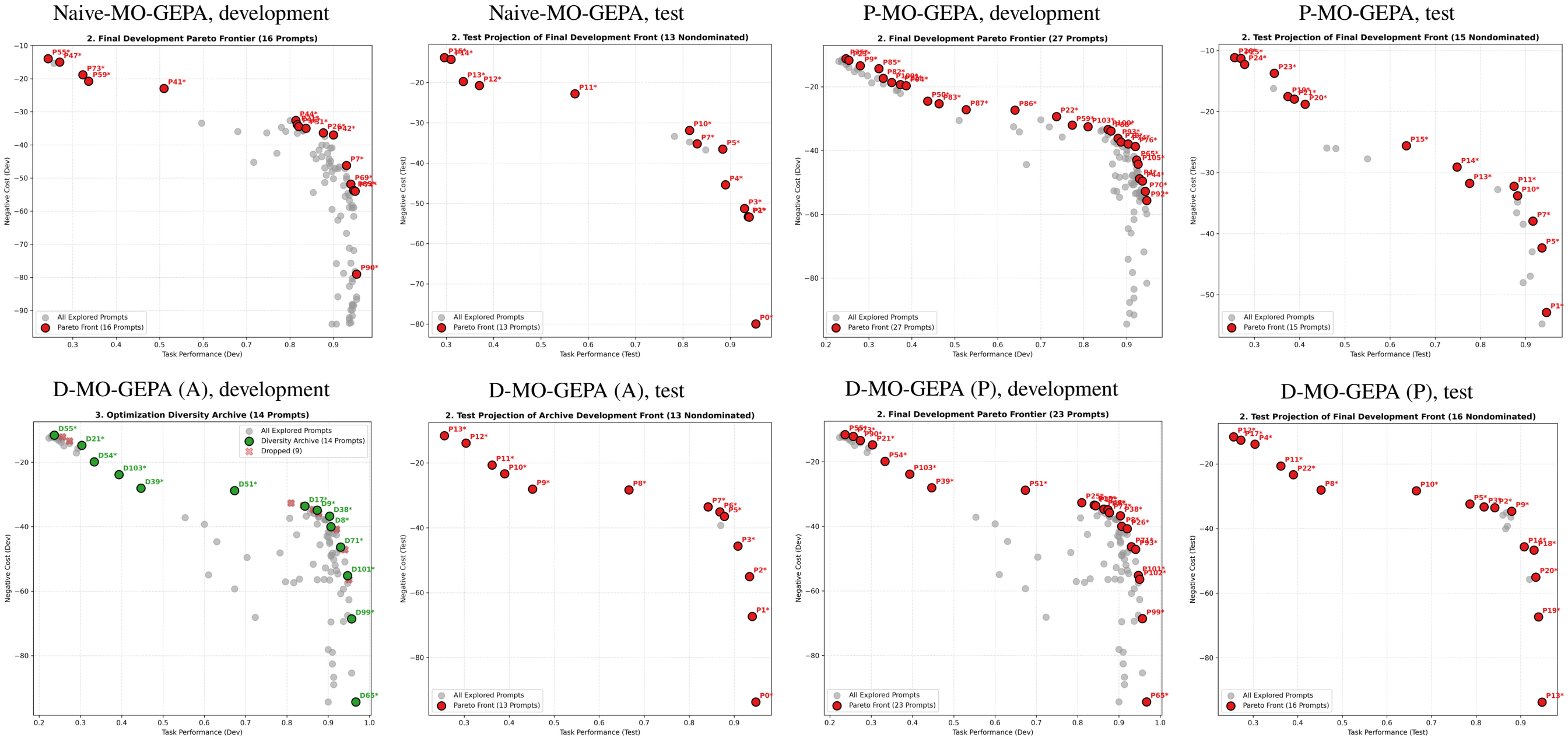


Figure S3: Mistral-3.2-24B, GSM8K, seed 44.

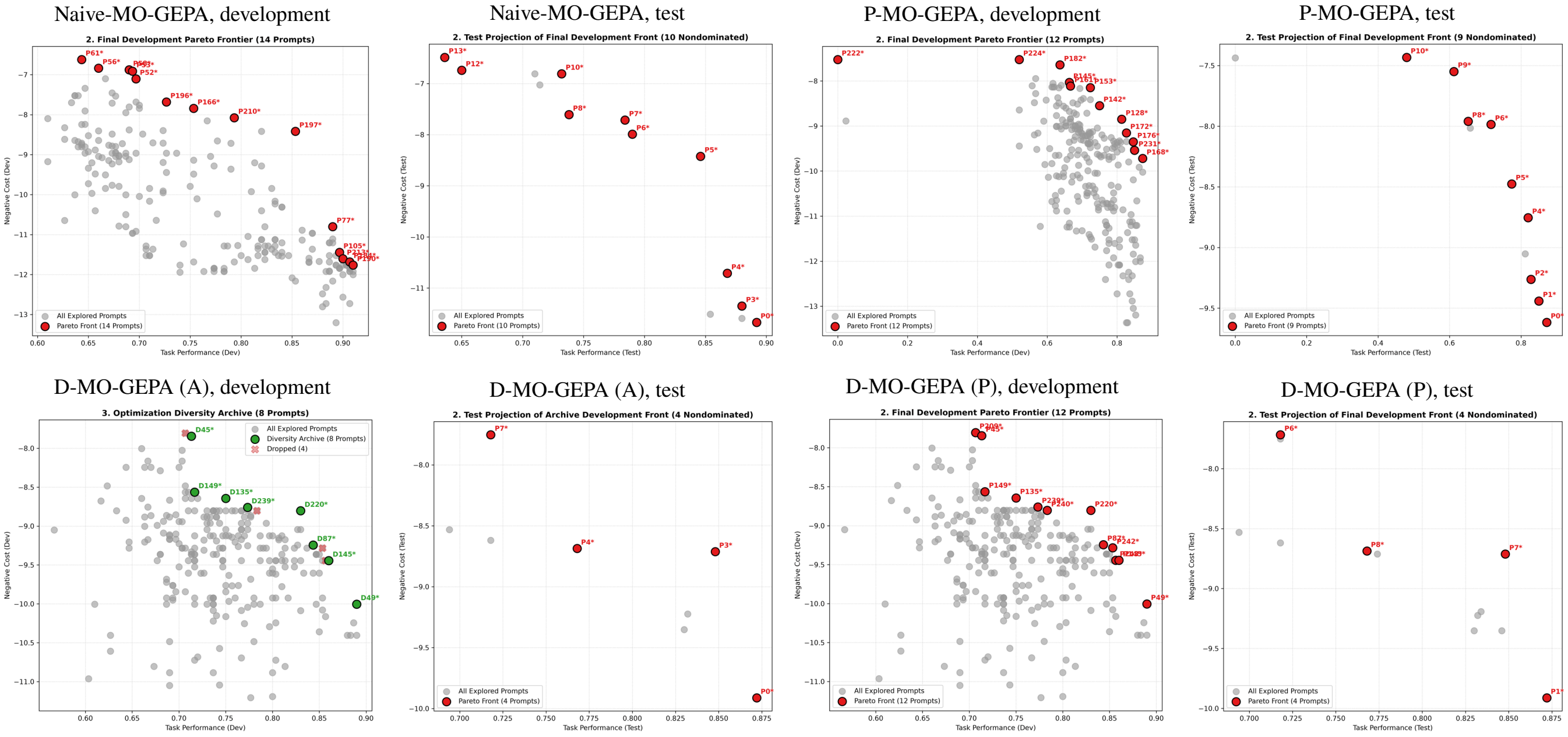


Figure S4: Mistral-3.2-24B, Subj, seed 42.

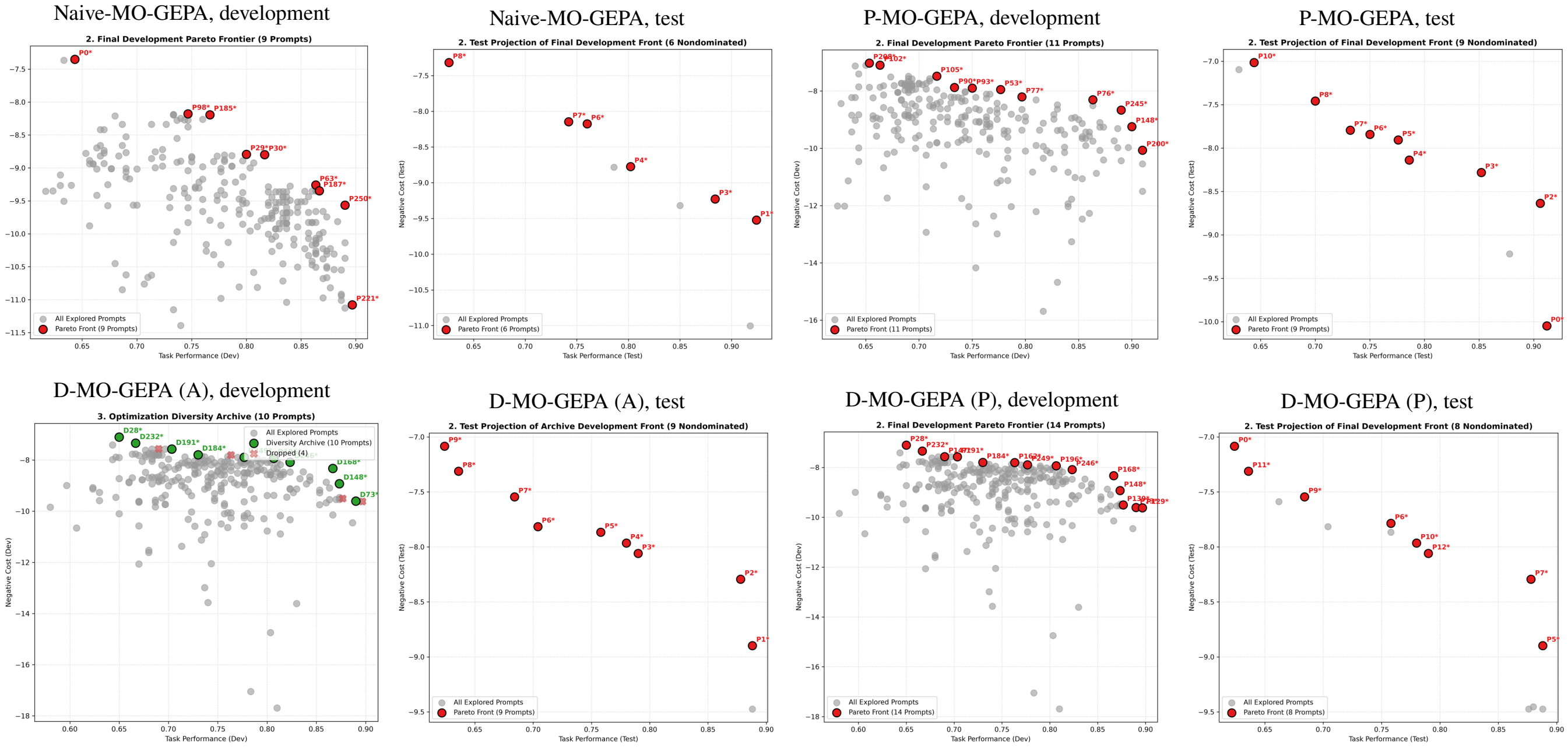


Figure S5: Mistral-3.2-24B, Subj, seed 43.

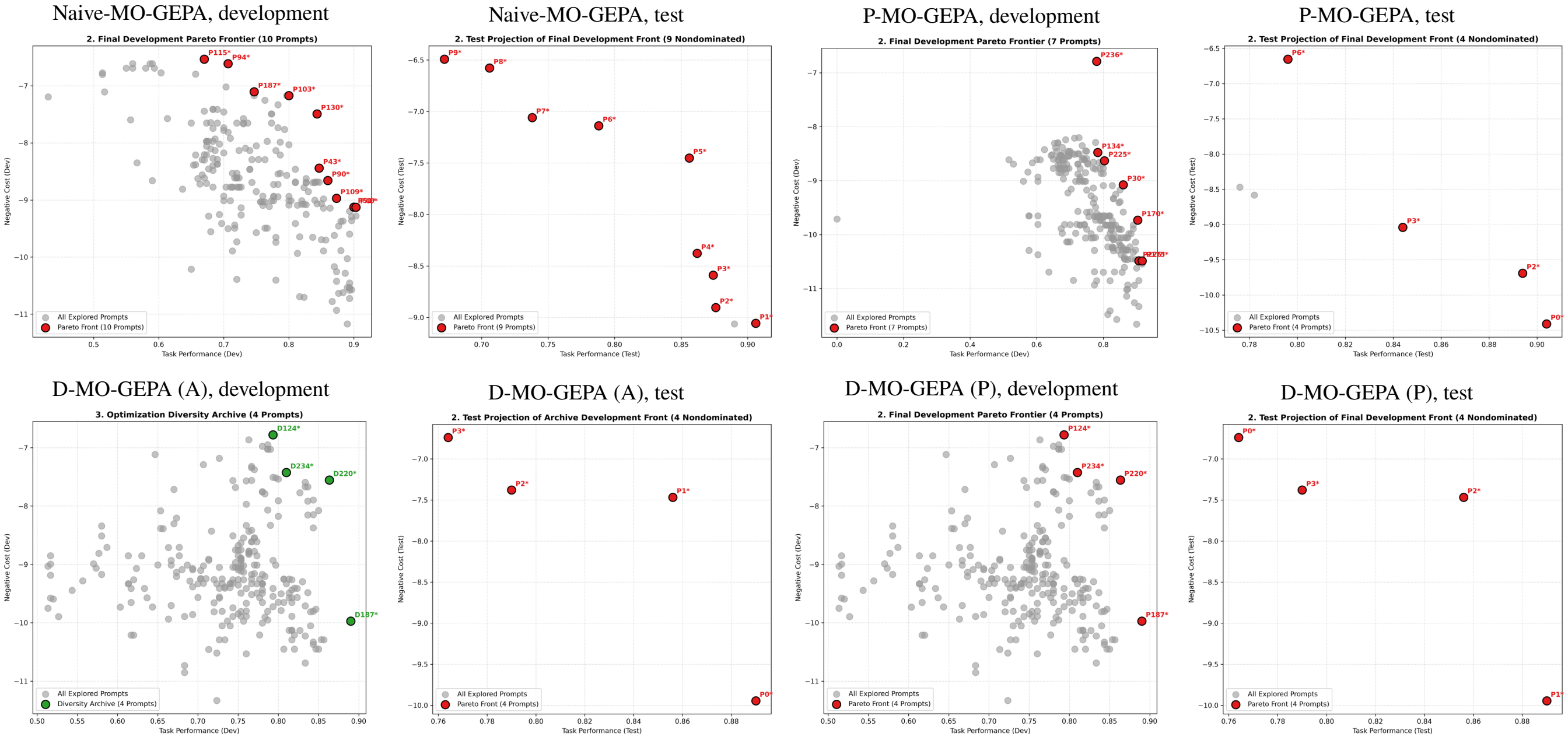


Figure S6: Mistral-3.2-24B, Subj, seed 44.

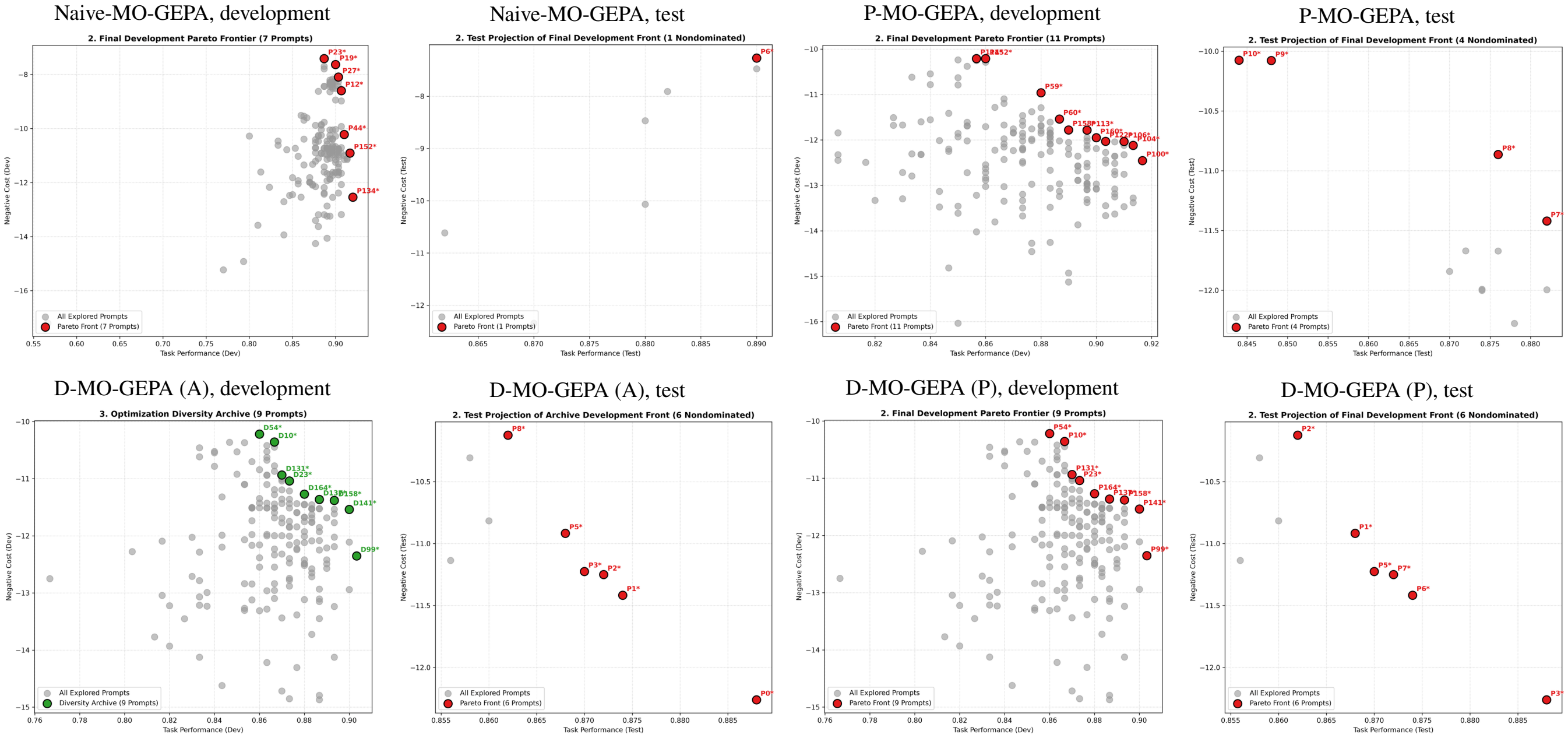


Figure S7: Mistral-3.2-24B, AG News, seed 42.

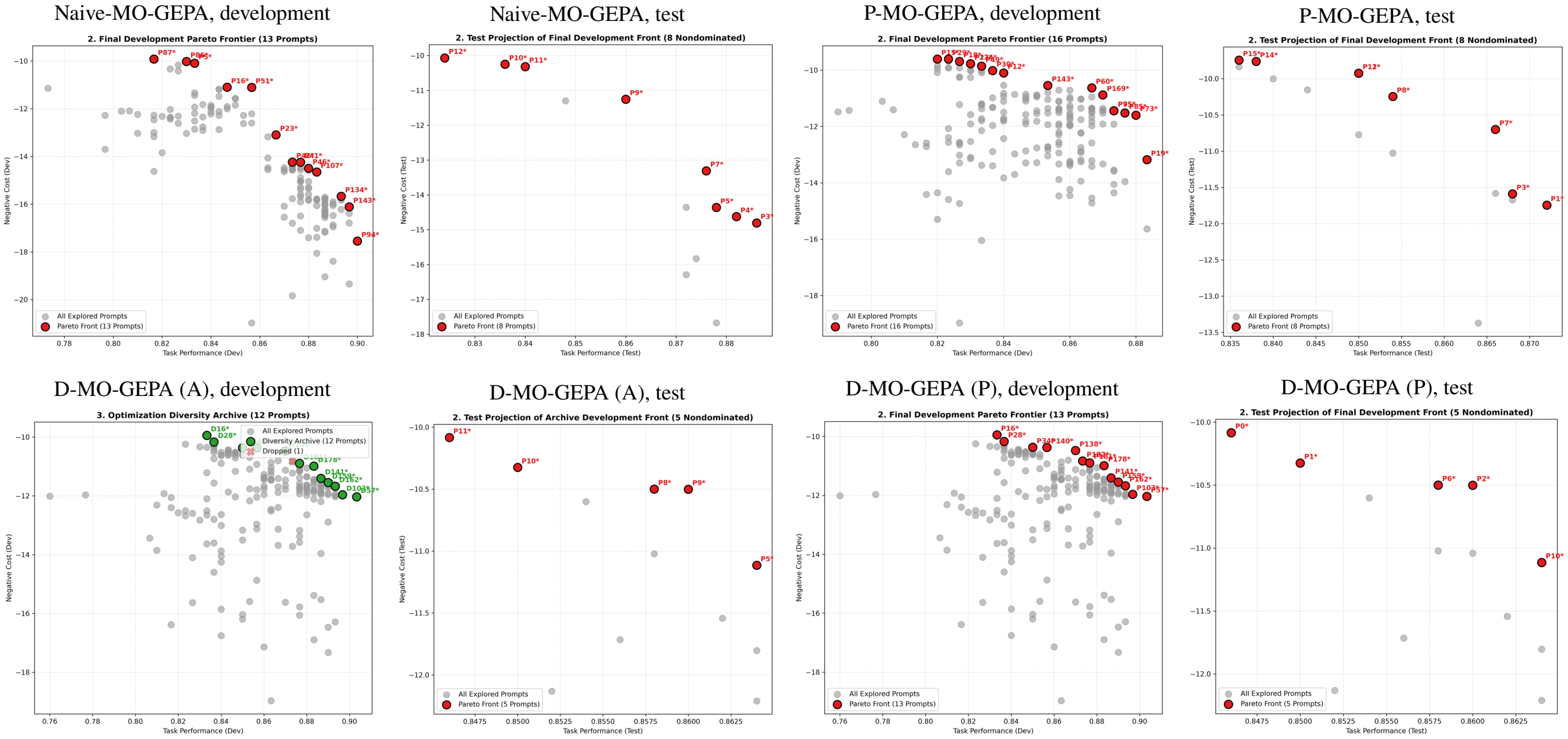


Figure S8: Mistral-3.2-24B, AG News, seed 43.

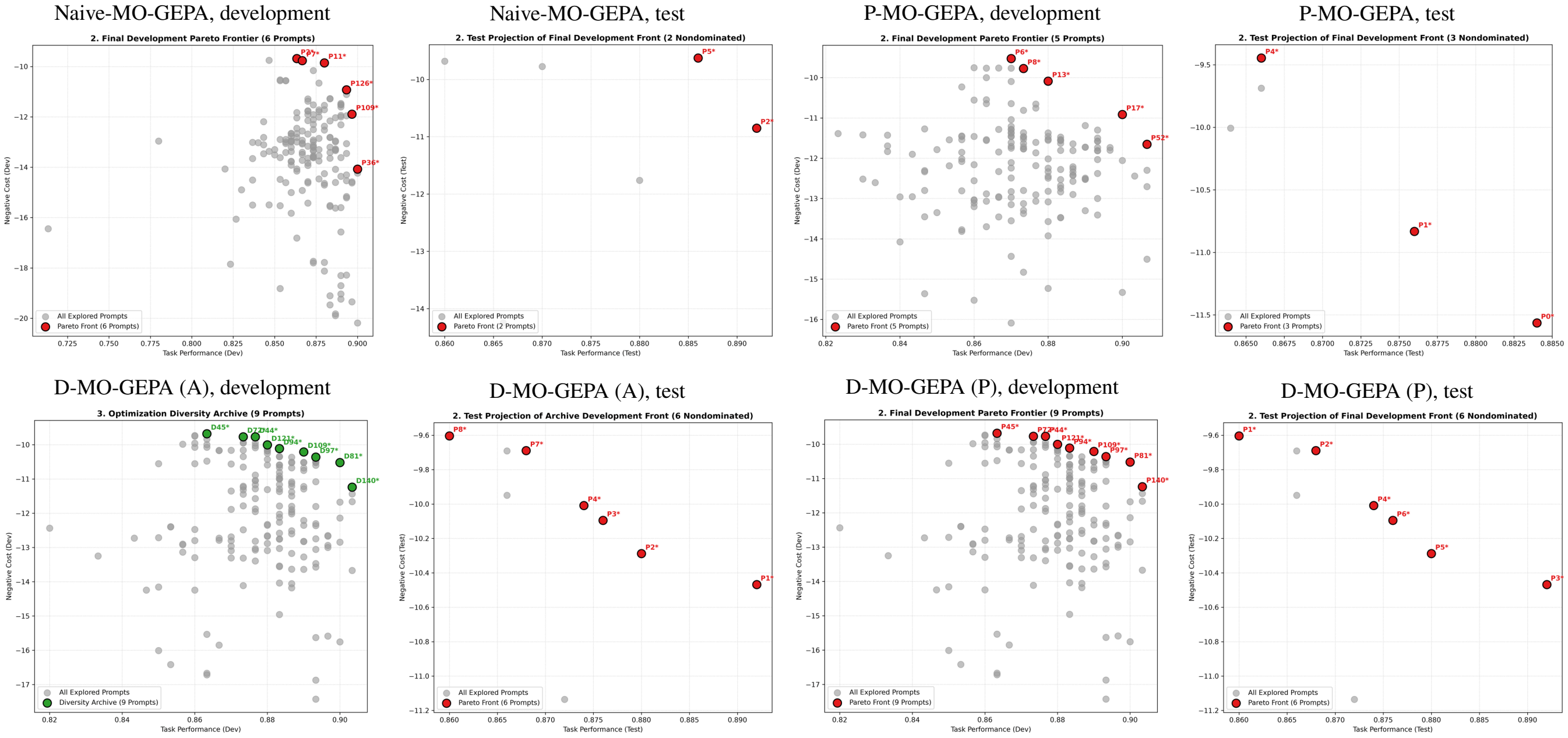


Figure S9: Mistral-3.2-24B, AG News, seed 44.

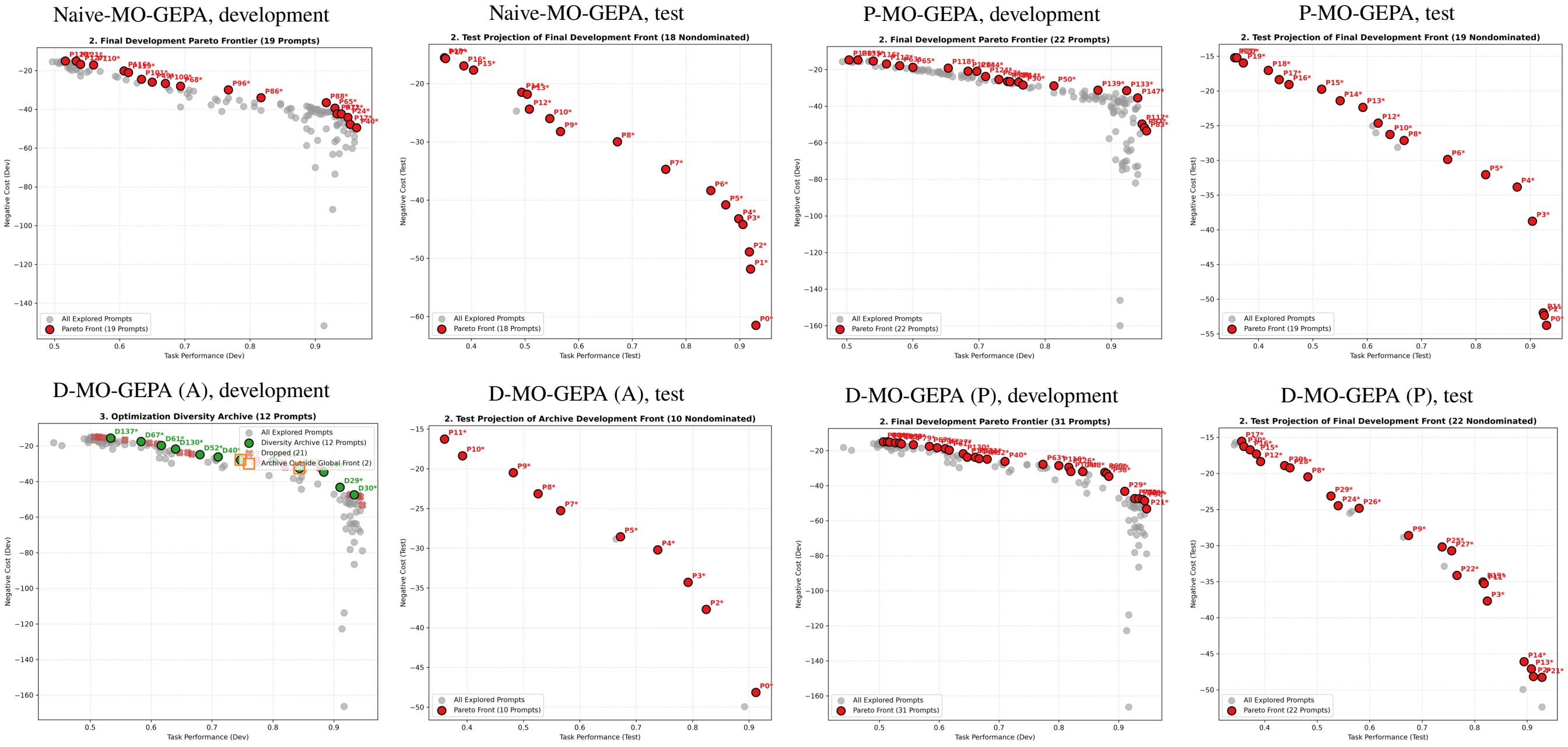


Figure S10: Qwen3-30B, GSM8K, seed 42.

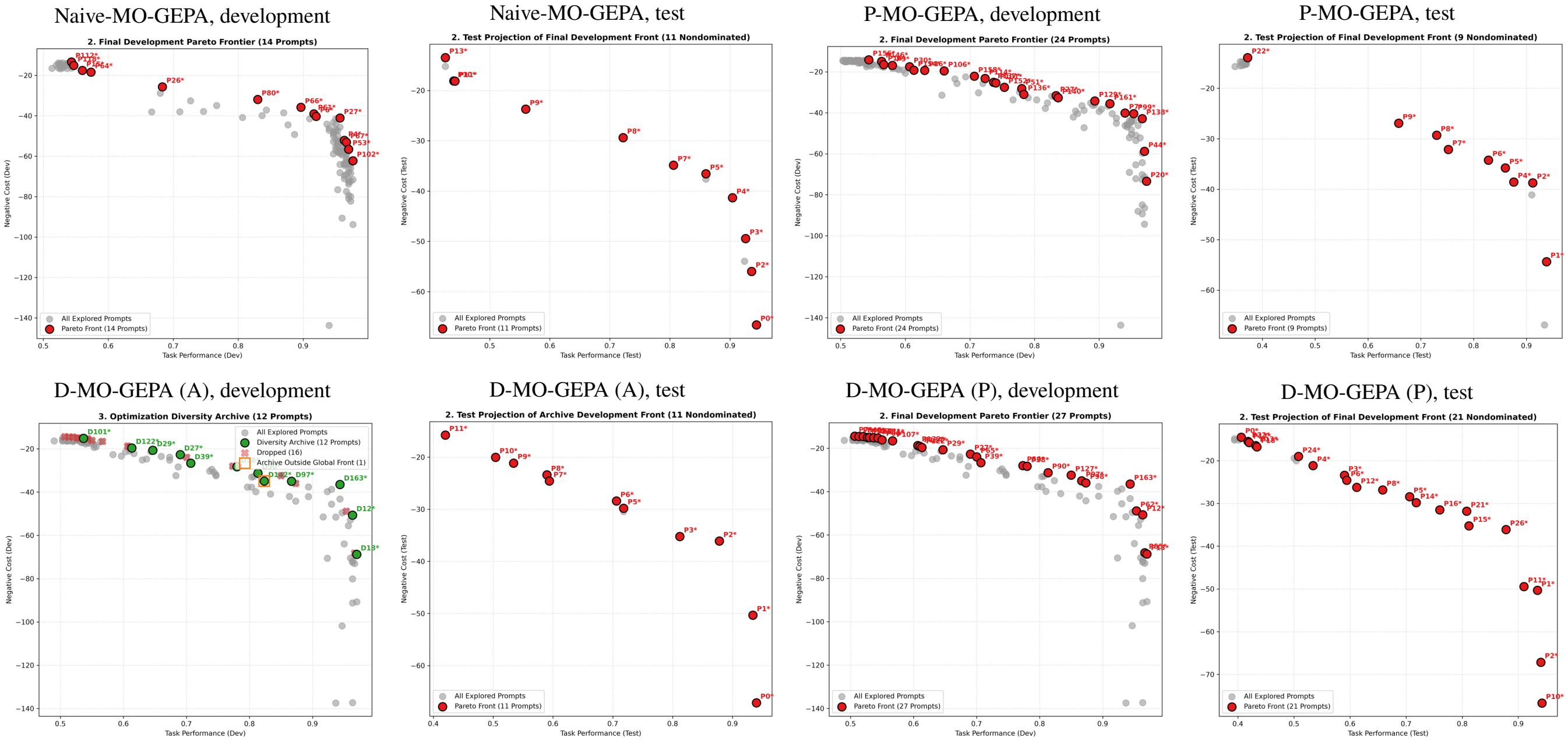


Figure S11: Qwen3-30B, GSM8K, seed 43.

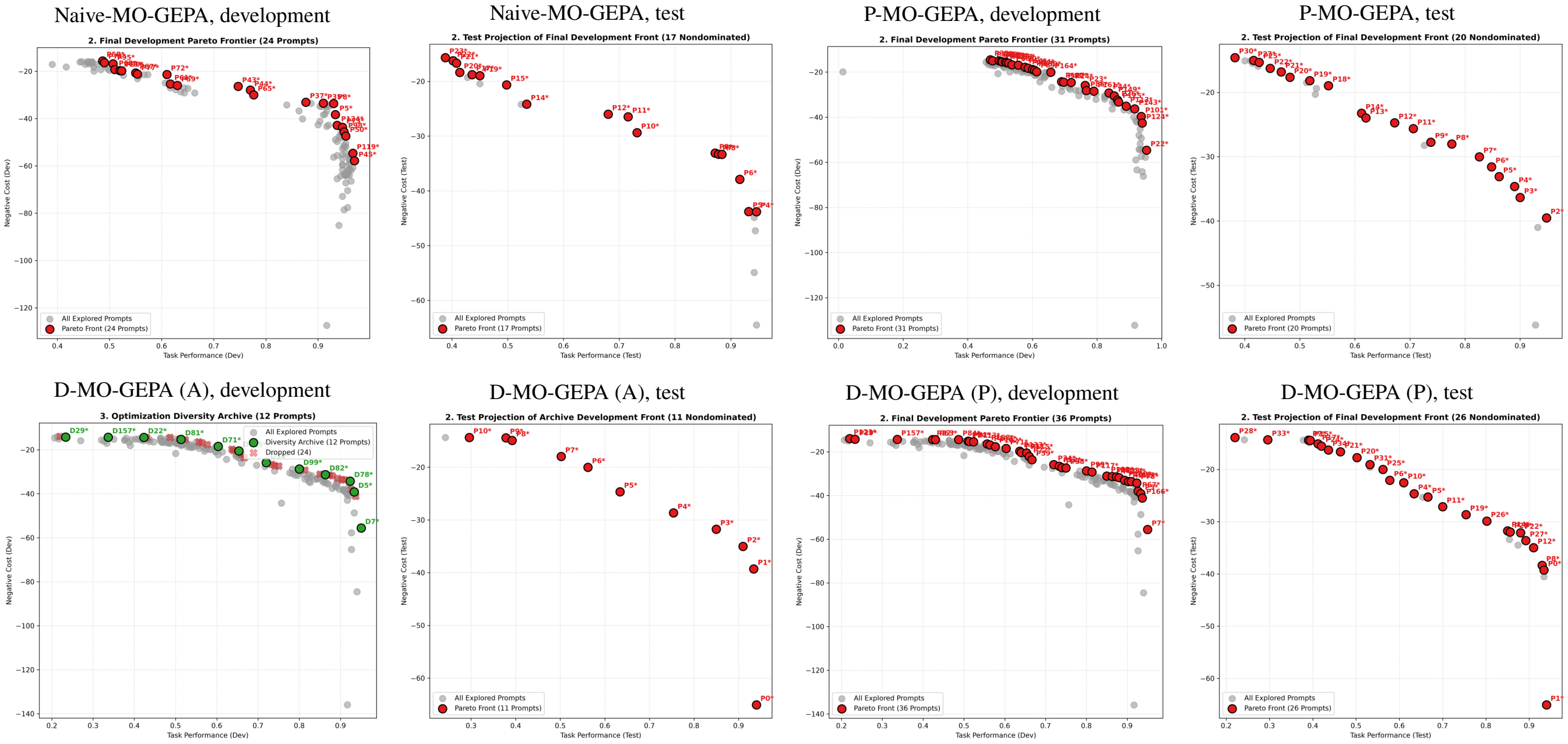


Figure S12: Qwen3-30B, GSM8K, seed 44.

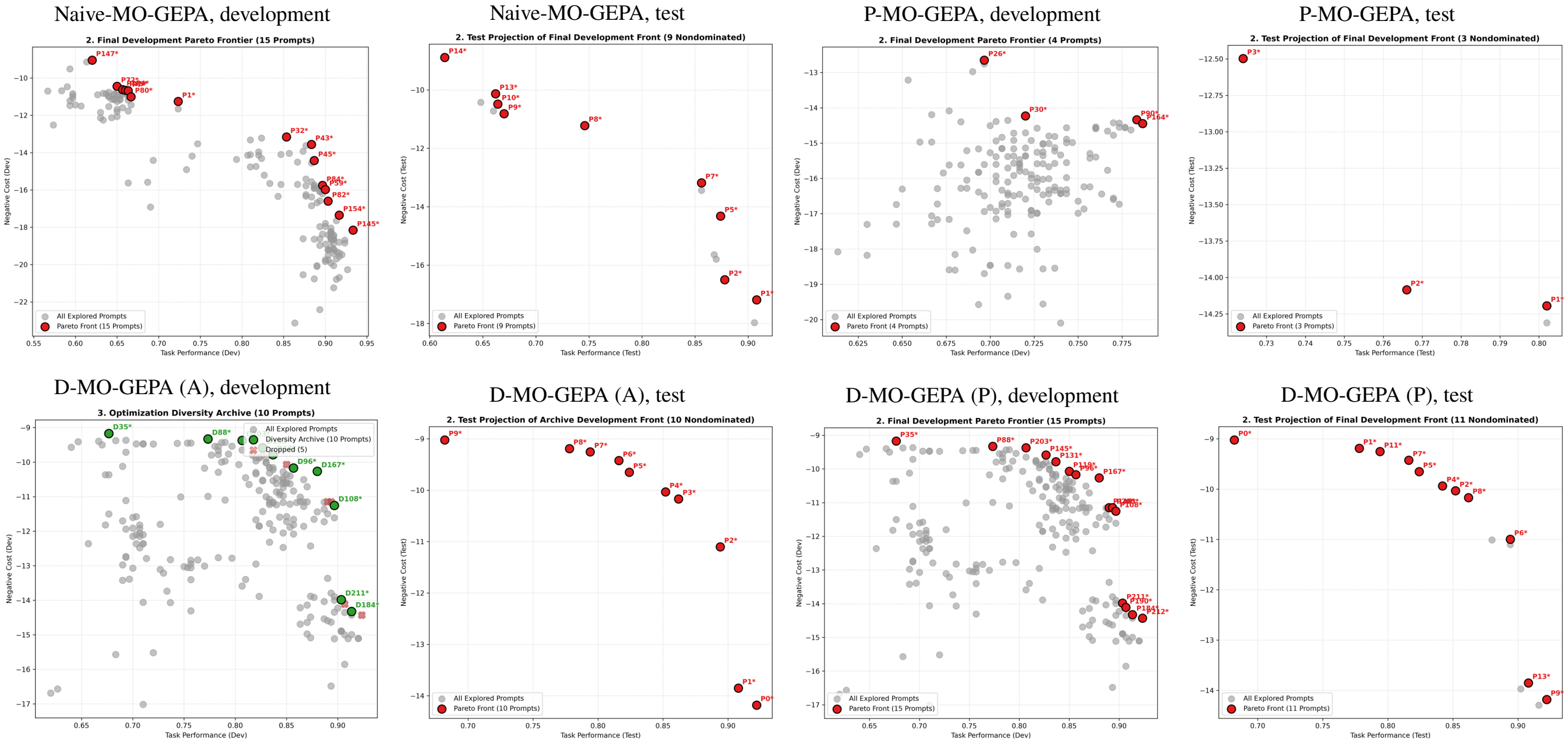


Figure S13: Qwen3-30B, Subj, seed 42.

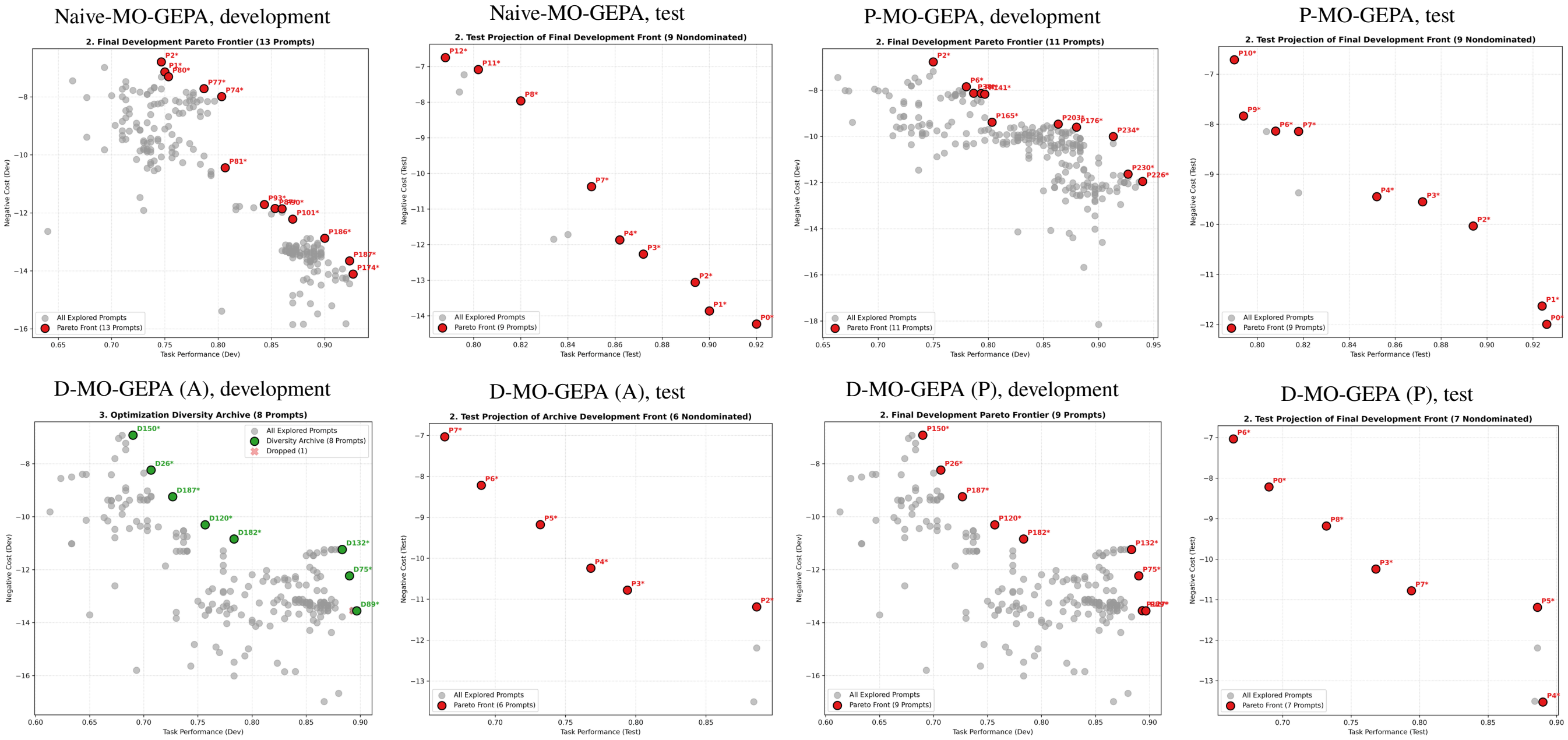


Figure S14: Qwen3-30B, Subj, seed 43.

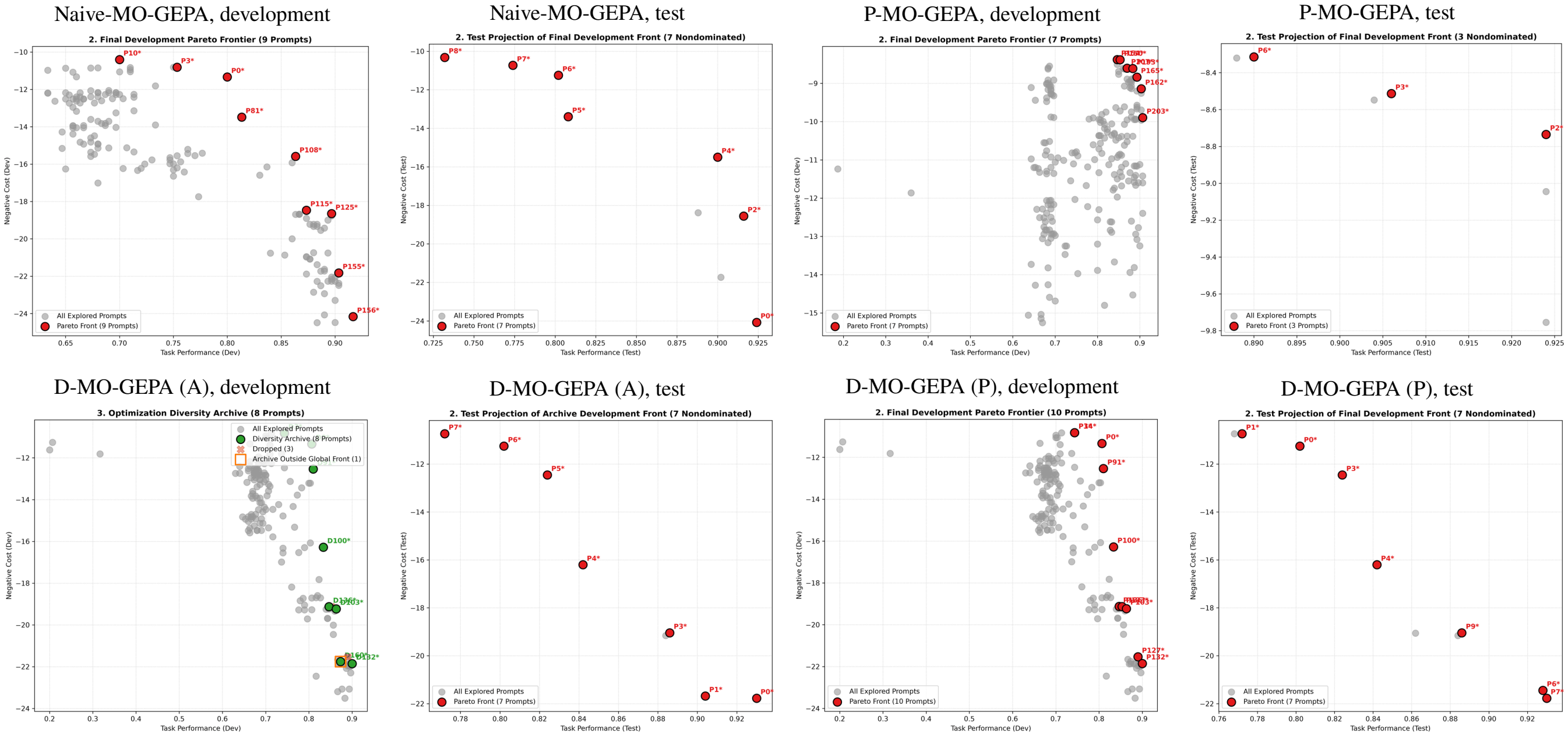


Figure S15: Qwen3-30B, Subj, seed 44.

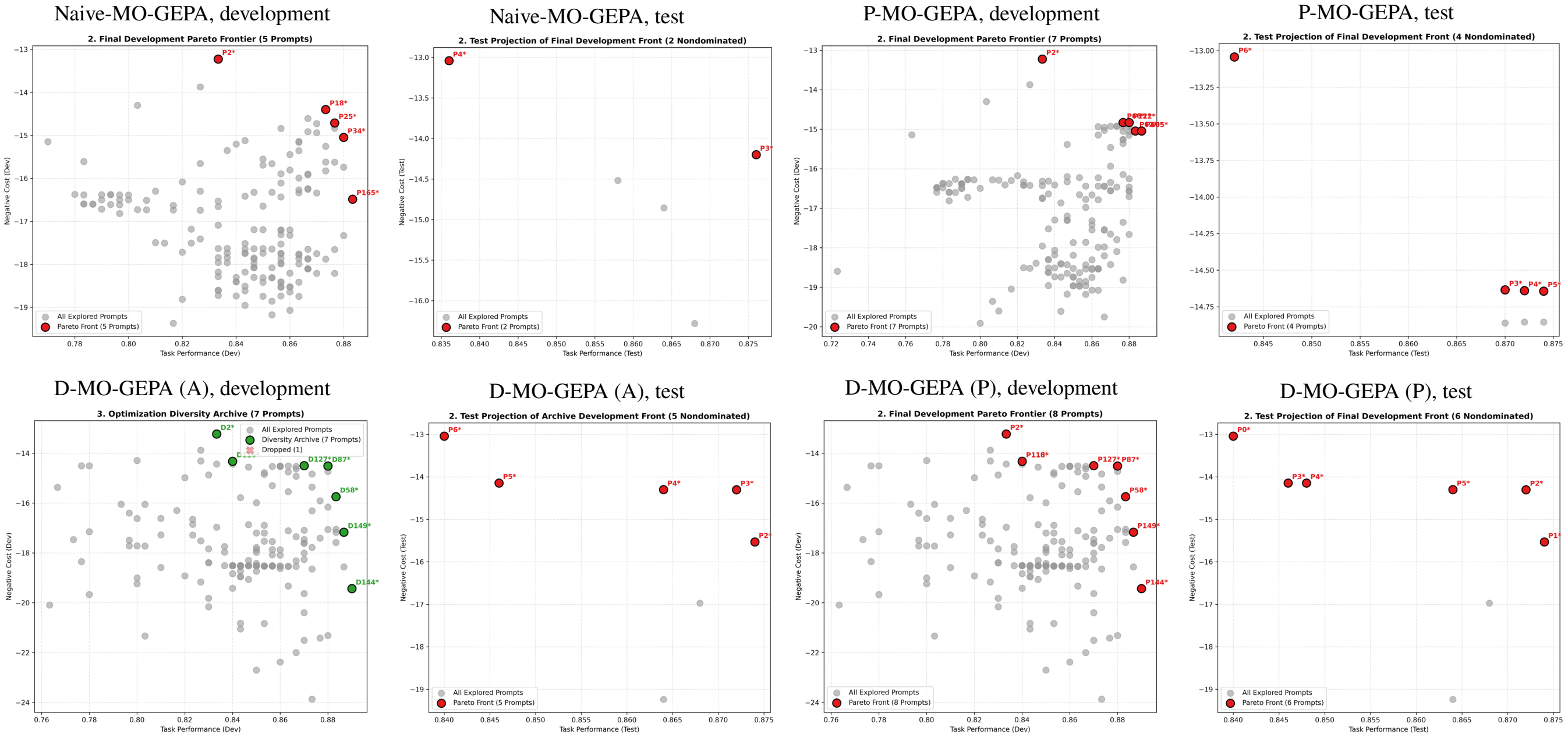


Figure S16: Qwen3-30B, AG News, seed 42.

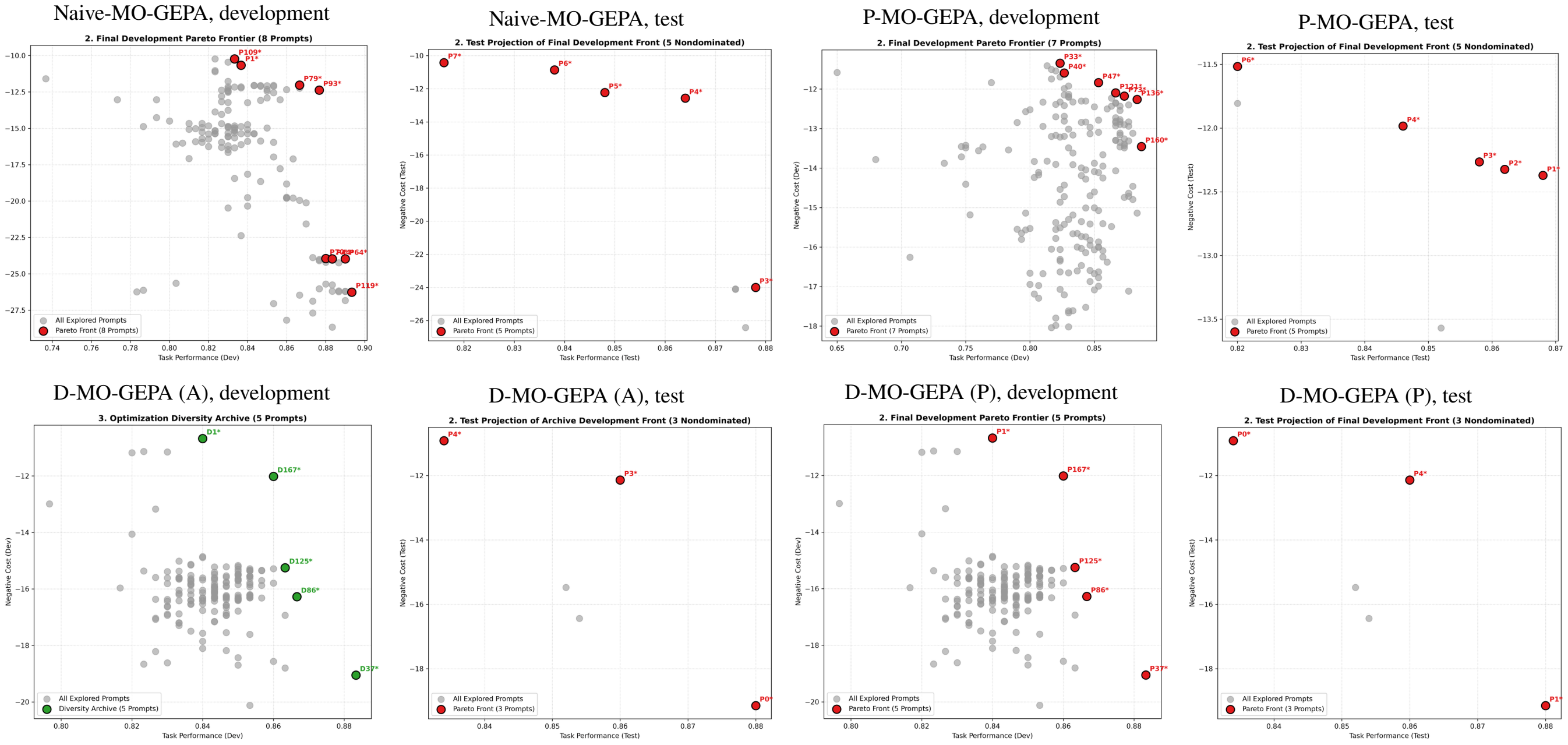


Figure S17: Qwen3-30B, AG News, seed 43.

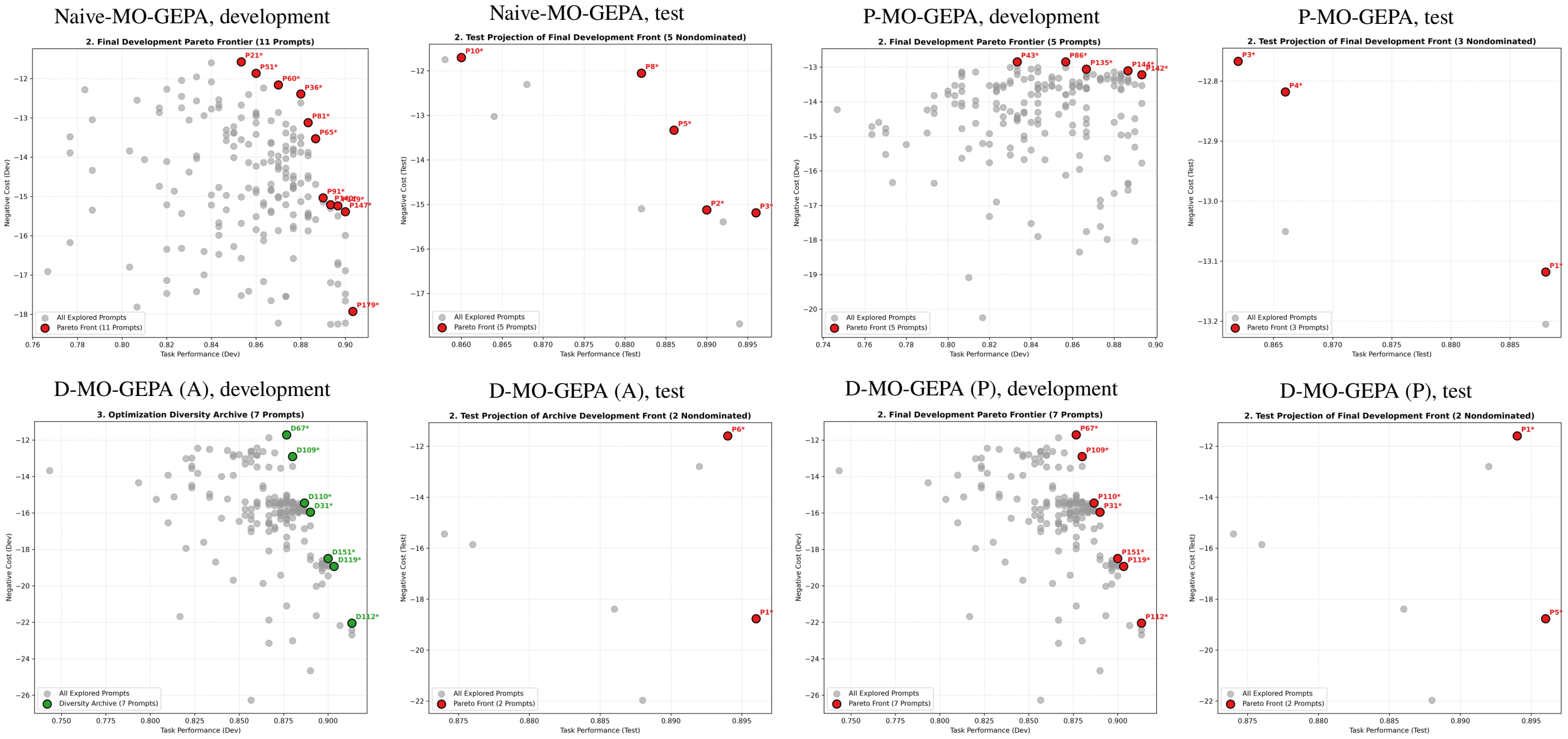


Figure S18: Qwen3-30B, AG News, seed 44.

# Per-run plots of single-objective GEPA

Figures S19 to S24 show the same development and test panels for our single-objective GEPA runs. GEPA optimizes accuracy only. In its development panels, the red points only mark which of its candidates are non-dominated in accuracy and cost; each test panel shows the single prompt it returns, whose test accuracy and cost are reported in Table 2 of the paper (per seed in Table S4).

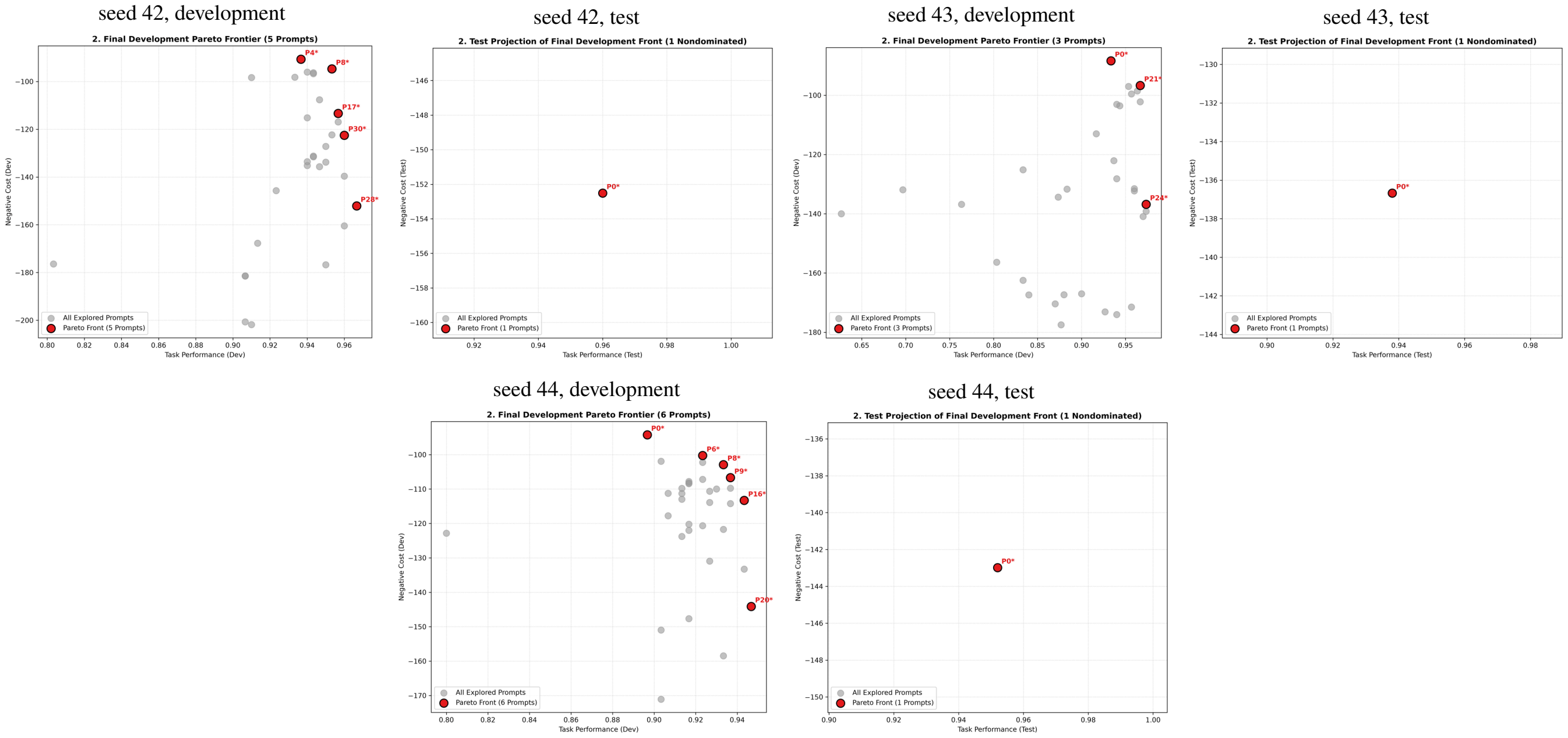


Figure S19: Single-objective GEPA, Mistral-3.2-24B, GSM8K.

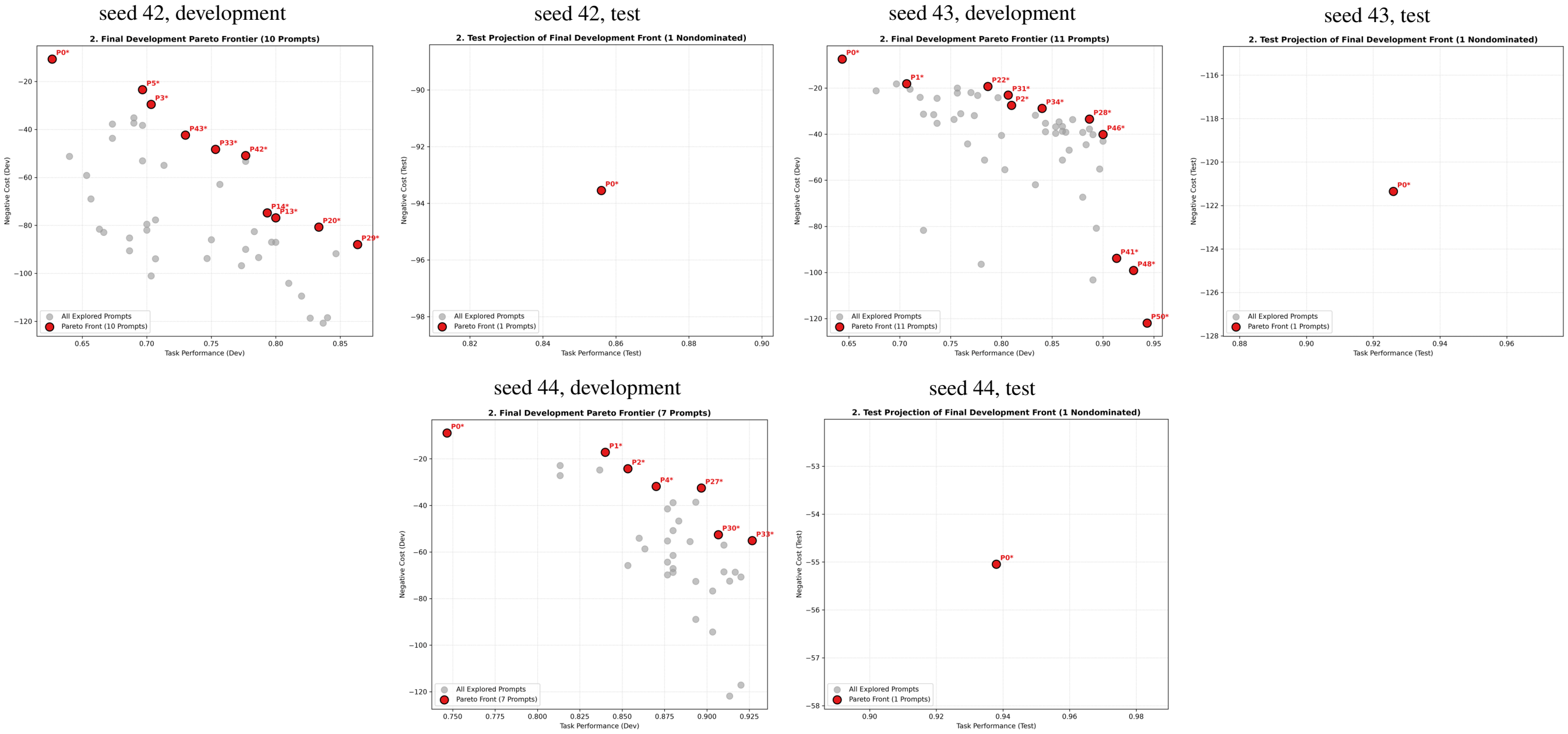



Figure S20: Single-objective GEPA, Mistral-3.2-24B, Subj.

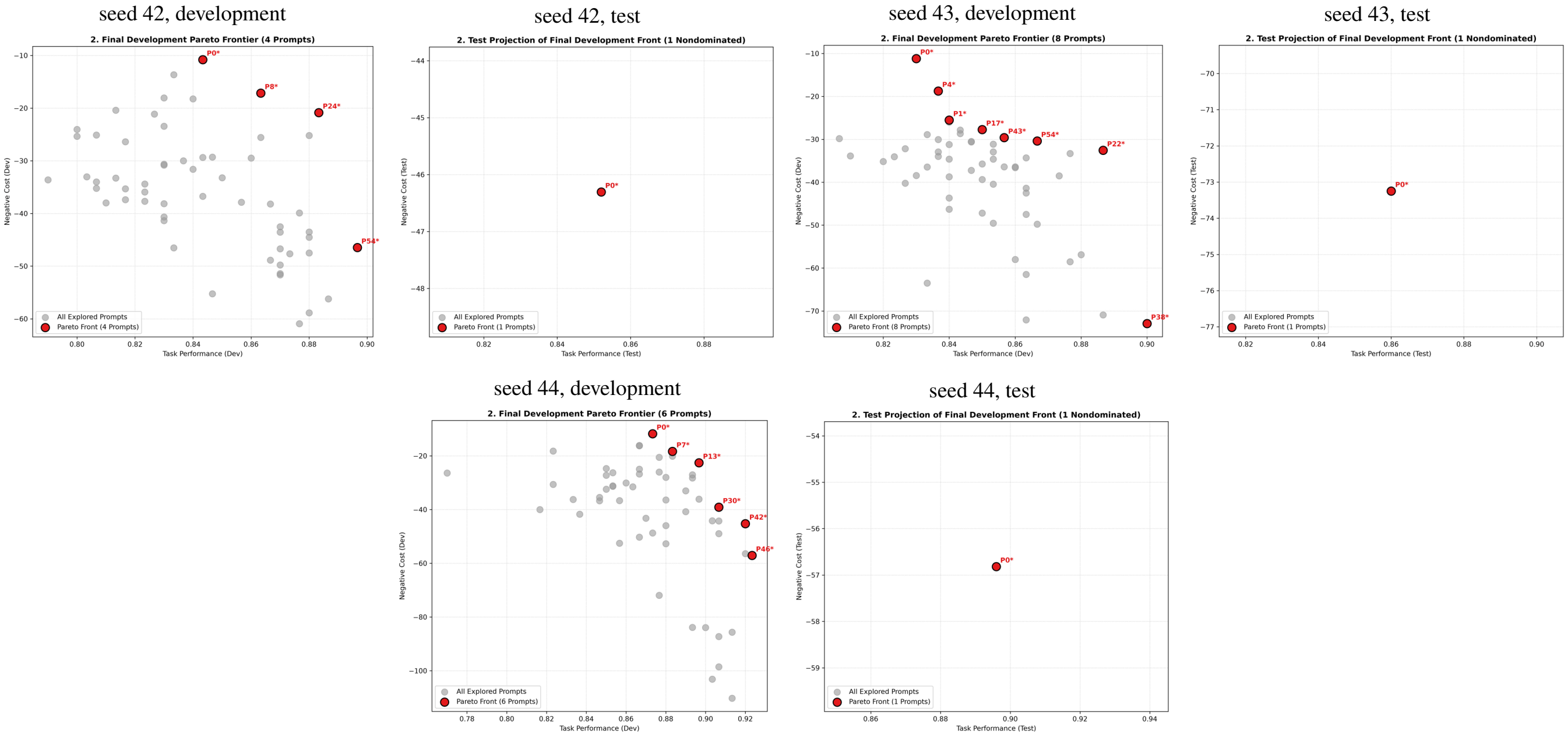



Figure S21: Single-objective GEPA, Mistral-3.2-24B, AG News.

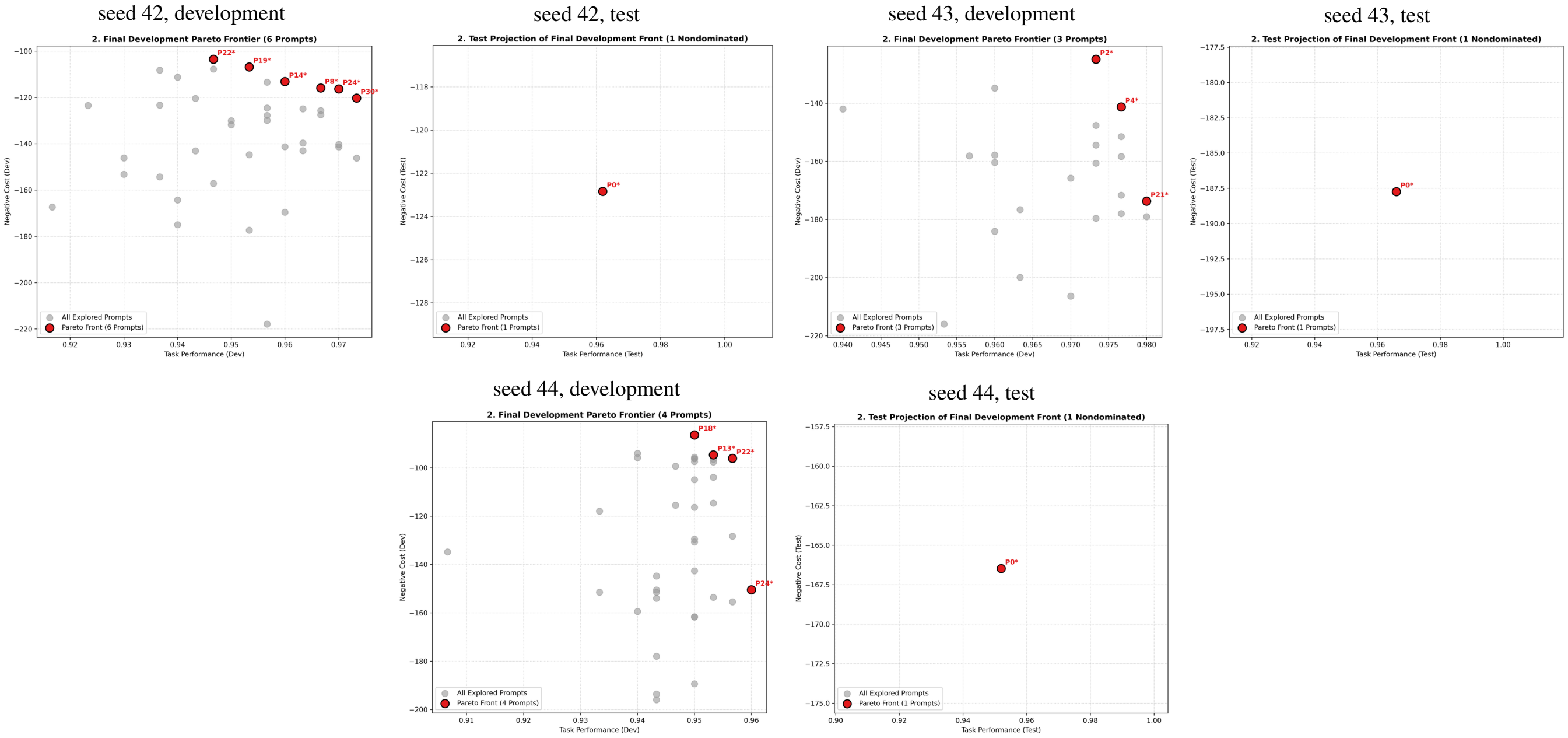


Figure S22: Single-objective GEPA, Qwen3-30B, GSM8K.

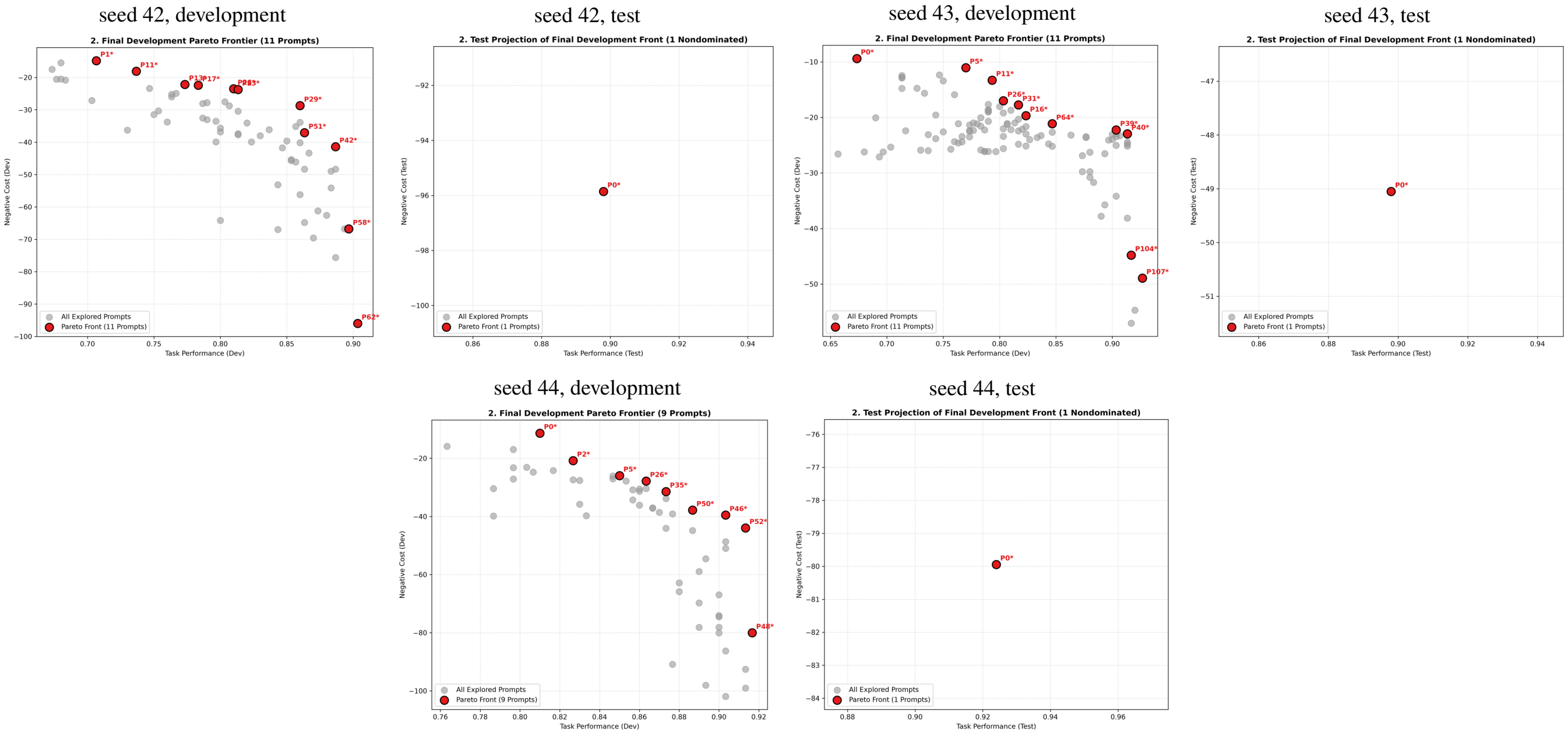


Figure S23: Single-objective GEPA, Qwen3-30B, Subj.

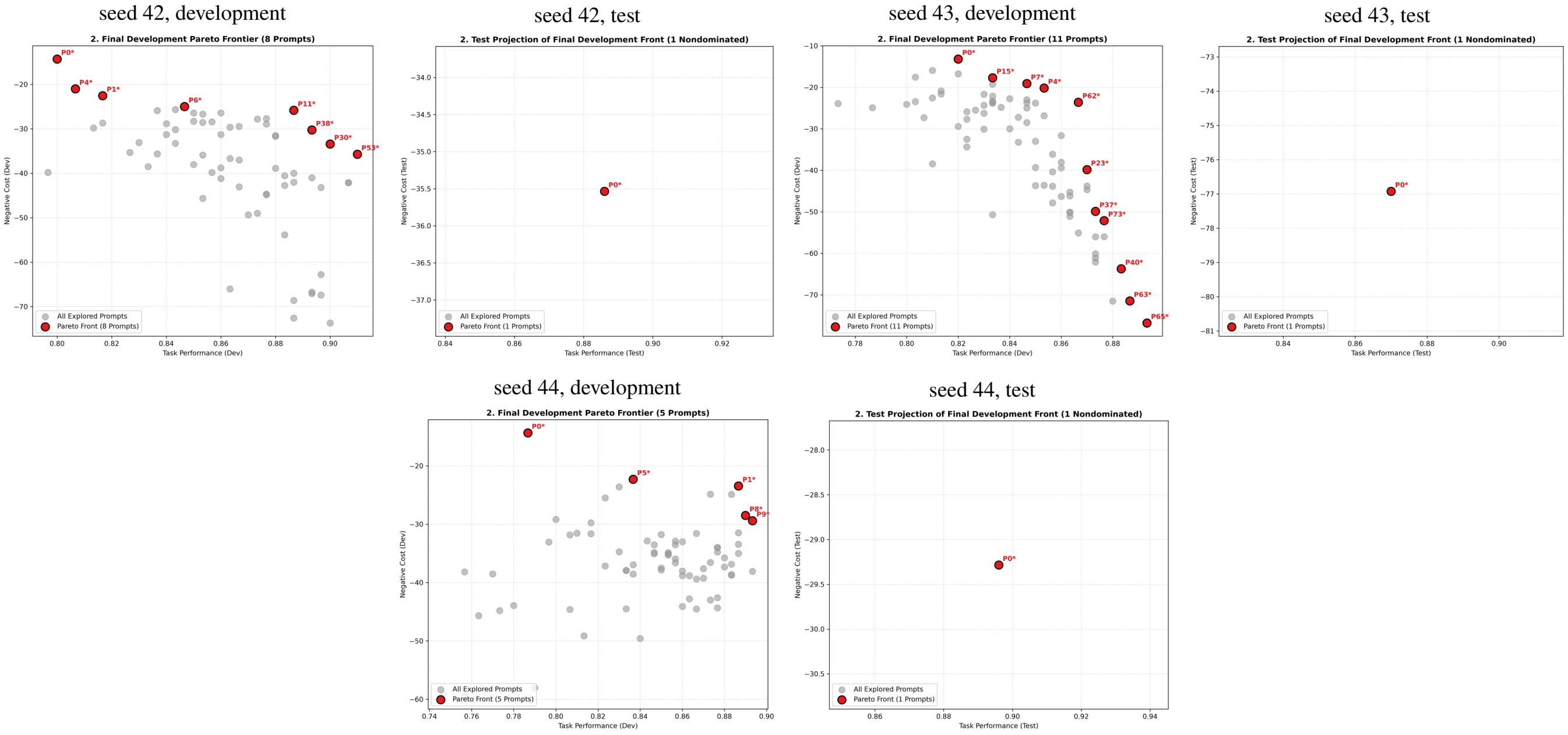


Figure S24: Single-objective GEPA, Qwen3-30B, AG News.




\end{document}